\pdfoutput=1
\documentclass[10pt]{article}

\usepackage[letterpaper,textwidth=6.5in,textheight=9.0in,headheight=14pt,headsep=0.22in,footskip=0.35in]{geometry}
\usepackage[T1]{fontenc}
\usepackage{lmodern}
\usepackage{microtype}
\usepackage{fancyhdr}
\usepackage{amsmath,amssymb,amsfonts,amsthm,mathtools,bm}
\usepackage{booktabs,multirow,array}
\usepackage{algorithm}
\usepackage{algpseudocode}
\usepackage{graphicx}
\usepackage{xcolor}
\usepackage[authoryear,round]{natbib}
\usepackage{hyperref}

\definecolor{citeblue}{HTML}{1B4F9C}
\definecolor{linkred}{HTML}{8C2D19}
\definecolor{headgray}{HTML}{4A5568}
\hypersetup{
  colorlinks=true,
  linkcolor=citeblue,
  citecolor=citeblue,
  urlcolor=citeblue
}

\makeatletter
\renewcommand{\section}{\@startsection{section}{1}{\z@}%
  {-2.2ex \@plus -0.5ex \@minus -0.2ex}%
  {1.2ex \@plus 0.3ex \@minus 0.2ex}%
  {\large\bfseries\sffamily\raggedright}}
\renewcommand{\subsection}{\@startsection{subsection}{2}{\z@}%
  {-1.8ex \@plus -0.4ex \@minus -0.2ex}%
  {0.7ex \@plus 0.2ex \@minus 0.1ex}%
  {\normalsize\bfseries\sffamily\raggedright}}
\renewcommand{\subsubsection}{\@startsection{subsubsection}{3}{\z@}%
  {-1.5ex \@plus -0.3ex \@minus -0.1ex}%
  {0.5ex \@plus 0.1ex}%
  {\normalsize\bfseries\sffamily\raggedright}}
\renewcommand{\paragraph}{\@startsection{paragraph}{4}{\z@}%
  {1.2ex \@plus 0.3ex \@minus 0.1ex}%
  {-1em}%
  {\normalsize\bfseries\sffamily}}

\newcommand{\affil}[1]{\gdef\@affil{#1}}
\newcommand{\email}[1]{\gdef\@email{#1}}
\gdef\@affil{}
\gdef\@email{}

\renewcommand{\@maketitle}{%
  \vbox{\hsize\textwidth
    \vskip 0.05in
    {\LARGE\bfseries\sffamily\raggedright \@title\par}
    \vskip 0.22in
    \noindent{\normalsize\bfseries \@author}\hfill{\small\itshape \@email}\par
    \vskip 0.04in
    \noindent{\small\itshape \@affil}\par
    \vskip 0.22in
  }%
}

\renewenvironment{abstract}{%
  \vskip 0.05in%
  \centerline{\large\bfseries\sffamily Abstract}%
  \vspace{0.5ex}%
  \list{}{\leftmargin=0.5in\rightmargin=0.5in\topsep=0pt\partopsep=0pt\parsep=\parskip}%
  \item\relax
}{%
  \endlist
  \vskip 1.2ex%
}
\makeatother

\fancypagestyle{firstpage}{%
  \fancyhf{}
  \lhead{\footnotesize\sffamily\color{headgray} Preprint}
  \rhead{}
  \cfoot{\small\thepage}

}

\makeatletter
\def\@listi{\leftmargin\leftmargini
  \parsep 2.5pt \@plus 1pt \@minus 0.5pt
  \topsep 3pt \@plus 1pt \@minus 1pt
  \itemsep 2.5pt \@plus 1pt \@minus 0.5pt}
\let\@listI\@listi
\makeatother

\theoremstyle{plain}
\newtheorem{theorem}{Theorem}[section]
\newtheorem{lemma}[theorem]{Lemma}
\newtheorem{proposition}[theorem]{Proposition}
\newtheorem{corollary}[theorem]{Corollary}

\theoremstyle{definition}

\theoremstyle{remark}
\newtheorem{remark}[theorem]{Remark}

\newcommand{\R}{\mathbb{R}}
\newcommand{\E}{\mathbb{E}}
\newcommand{\N}{\mathbb{N}}
\newcommand{\St}{\mathrm{St}}
\newcommand{\Qset}{\mathcal{Q}}
\newcommand{\Wset}{\mathcal{W}}
\newcommand{\Sk}{\mathcal{S}_{\kappa}}
\newcommand{\infours}{\inf\nolimits_{\mathrm{ours}}}
\newcommand{\infnorm}{\inf\nolimits_{\mathrm{norm}}}
\newcommand{\infbsq}{\inf\nolimits_{\mathrm{bsq}}}
\newcommand{\mname}[1]{\textup{\texttt{#1}}}
\newcommand{\sg}{\operatorname{sg}}
\newcommand{\signpm}{\operatorname{sign}_{\pm}}
\newcommand{\Diag}{\operatorname{Diag}}
\newcommand{\diag}{\operatorname{diag}}
\newcommand{\tr}{\operatorname{tr}}
\newcommand{\col}{\operatorname{col}}
\newcommand{\rank}{\operatorname{rank}}
\newcommand{\clip}{\operatorname{clip}}
\newcommand{\clamp}{\operatorname{clamp}}
\newcommand{\Ud}{U_{\mathrm{d}}}
\newcommand{\Ltask}{R}
\newcommand{\Hmf}{\mathcal{H}_{\mathrm{MF}}}

\algrenewcommand\algorithmicrequire{\textbf{Input:}}
\algrenewcommand\algorithmicensure{\textbf{Output:}}
\algrenewcommand\algorithmiccomment[1]{\hfill{\color{gray}\footnotesize$\triangleright$~#1}}

\title{Non-Orthogonal Binary Hypercube Quantization\\for Discrete Visual Tokenization}
\author{Wenxin Li, Anzhe Jiang, Qi Gao, Yin Ma, Hai Wei, Kai Wen}
\affil{Beijing QBoson Quantum Technology Co., Ltd., Beijing, China}
\email{liwx@boseq.com, wenk@boseq.com}
\date{}

\begin{document}
\maketitle
\thispagestyle{firstpage}

\begin{abstract}
Scaling discrete visual tokenizers to exponentially large vocabularies ($2^b$ states from $b$ bits per token) faces a sharp tension between memory efficiency and geometric expressivity.
Explicit vector quantization incurs $O(2^b D)$ lookup overhead and severe codebook collapse, whereas lookup-free implicit quantizers (FSQ, LFQ, BSQ) avoid explicit tables only by confining codewords to axis-aligned or orthonormal spherical lattices and binding discrete assignment to coordinatewise signs.
We introduce \emph{Non-Orthogonal Binary Hypercube Quantization}, which synthesizes $2^b$ anisotropic codewords from a compact learnable generator $W \in \R^{D \times b}$ ($O(Db)$ parameters) without spherical encoder normalization or orthogonality constraints.
To train coupled non-orthogonal discrete codes stably at scale, we combine: (i) a memory-free \emph{transient mini-batch finite-step Split-ADMM} scheme with per-token incumbent retention, eliminating dataset-scale dual state while keeping deployment inference single-pass and stateless; (ii) \mname{BlockExactGEMM}, a shared-coupling GPU Ising solver that accelerates exact $2^{10}$-state block sweeps across all spatial tokens via dense Tensor-Core matrix multiplications; (iii) spectrally conditioned EMA codebook updates via exact $O(b \log b)$ Frobenius projection onto a bounded-condition-number cone $\Sk$; and (iv) differentiable mean-field binary R\'enyi-2 entropy regularization computed in $O(M^2 b)$ time.
Theoretically, we prove a global primal infimum hierarchy $\infours \le \infnorm \le \infbsq$ under matched objectives---including high-dimensional orthogonal subspace embeddings ($D \ge b$) and four constructive neural regimes---characterize the irreducible radial alignment floor imposed by spherical normalization, and prove an exact if-and-only-if theorem showing that affine sign heads incur strictly higher population distortion than nearest-codeword assignment for almost every non-orthogonal generator (with explicit $\lfloor b/2 \rfloor / 8000$ isotropic cube and $4^b/(b+1)^2$ exponential 1D separation witnesses).
On controlled 20-bit ($2^{20}$ states) CIFAR-10 benchmarks, our $1.6\text{ KB}$ \mname{zq20} tokenizer achieves the best 4-seed reconstruction ($\mathrm{rFID32} = 9.61 \pm 0.11$) and strict-discrete DiT-Flow generation ($\mathrm{gFID32} = 17.93 \pm 0.37$, winning $4/4$ seeds over LFQ, BSQ, and FSQ), while our tokenizers reduce matched purely discrete autoregressive test NLL by $15.6\text{--}96.9\text{ bits/img}$ at only $+15\%$ full-training overhead over BSQ and $7.5\times$ solver speedup over multi-start coordinate descent.
\end{abstract}

\section{Introduction}
\label{sec:intro}

Discrete visual tokenization converts high-dimensional signals into compact sequences of discrete indices, serving as the foundational interface for both autoregressive (AR) generative models~\citep{oord2017vqvae,esser2021vqgan,yu2024magvit2,tian2024var} and latent flow or diffusion transformers~\citep{rombach2022ldm,peebles2023dit,yao2025vavae}.
Increasing the nominal bitrate $b$ per spatial token expands the representational capacity exponentially to $2^b$ distinct states, reducing reconstruction distortion and preserving fine semantic detail.
At modern high-bitrate regimes such as $b = 20$ bits/token ($2^{20} = 1{,}048{,}576$ states), however, existing discrete tokenizers face a fundamental trade-off between \emph{parameter compactness} and \emph{codebook geometry}.

Classical vector quantization (VQ-VAE, \citealp{oord2017vqvae}; VQGAN, \citealp{esser2021vqgan}) stores an explicit $2^b \times D$ lookup table, rendering million-entry vocabularies impractical due to $O(2^b D)$ memory and nearest-neighbor lookup cost as well as severe codebook collapse~\citep{yu2022vitvqgan,zhu2025simvq}.
Multi-codebook factorizations such as Product Quantization (PQ, \citealp{jegou2011pq}) and Residual Vector Quantization (RVQ, \citealp{zeghidour2022soundstream,lee2022rqvae}) reduce storage to $O(K 2^{b/K} D)$, yet still maintain hundreds of kilobytes of unstructured lookup entries whose dispersed ambient vertices can degrade downstream continuous generative priors.
Conversely, lookup-free implicit quantizers---Finite Scalar Quantization (FSQ, \citealp{mentzer2024fsq}), Lookup-Free Quantization (LFQ, \citealp{yu2024magvit2}), and Binary Spherical Quantization (BSQ, \citealp{zhao2025bsq})---eliminate explicit tables by mapping $b$ binary or scalar coordinates directly to fixed hypercube corners or orthonormal spherical projections.
While memory-efficient, these implicit schemes enforce three rigid geometric restrictions: (1) an axis-aligned or orthonormal generator with zero off-diagonal bit coupling ($G = W^\top W$ diagonal), (2) forced unit-norm spherical normalization on encoder features (in BSQ), and (3) coordinatewise sign or rounding assignment.
Restricting $G$ to be diagonal locks the codebook into an axis-aligned hyperrectangle and forces every Voronoi cell to be an axis-aligned orthant, preventing the quantizer from adapting to correlated, anisotropic feature manifolds without inflating the bit budget.

This tension motivates our central question: \emph{Can we preserve the $O(Db)$ memory compactness of implicit binary tokenizers while unlocking unconstrained non-orthogonal hypercube geometry, fast GPU combinatorial assignment, and rigorous optimization guarantees?}

We answer this question affirmatively by introducing \textbf{Non-Orthogonal Binary Hypercube Quantization}.
Each token is represented by binary spins $q_i \in \{-1, +1\}^b$ synthesized linearly through a compact learnable generator $W \in \R^{D \times b}$ ($c_i = W q_i$, requiring only $1.6\text{--}5.1\text{ KB}$ at $b=20$ for $D \in \{20, 64\}$) without spherical encoder normalization or column orthogonality constraints.
Relaxing orthogonality introduces a non-zero hollow coupling matrix $J = W^\top W - \Diag(\diag(W^\top W))$, transforming nearest-codeword assignment from trivial coordinatewise sign rounding into a coupled binary quadratic (Ising/QUBO) optimization problem~\citep{beck2000bqp} and rendering BSQ's factorized bit-marginal entropy intractable.
We resolve all four algorithmic challenges---coupling decoupling, combinatorial assignment, spectral stability, and joint entropy regularization---within a unified training framework:
\begin{itemize}
  \item \textbf{Memory-free transient Split-ADMM:} Rather than maintaining dataset-scale persistent dual variables (which exceed single-GPU memory at ImageNet scale), we initialize transient mini-batch consensus and dual states on the fly, execute $m$ proximal splitting steps with per-token incumbent retention, and discard all ADMM states immediately after each iteration so deployment inference remains strictly single-pass and stateless.
  \item \textbf{Shared-coupling GPU \mname{BlockExactGEMM} solver:} Exploiting the fact that all $M$ tokens in a mini-batch share the identical $b \times b$ coupling matrix $J$, we decompose randomized block sweeps (up to $b_{\max}=10$ bits per block, $2^{10}=1{,}024$ states) into dense Tensor-Core matrix multiplications, solving $b \le 10$ globally in a single pass and dominating multi-start coordinate descent in both speed and energy gap at $b = 20$.
  \item \textbf{Exact spectral-cone \mname{Projected-EMA} and mean-field R\'enyi-2 entropy:} We prevent dead-bit singular-value collapse via a Lipschitz-calibrated EMA gradient step followed by the exact $O(b \log b)$ Frobenius projection onto the bounded-condition-number cone $\Sk$, and generalize BSQ's entropy regularizer via damped mean-field variational inference~\citep{wainwright2008graphical} paired with exact $O(M^2 b)$ pairwise R\'enyi-2 collision entropy~\citep{renyi1961entropy}.
\end{itemize}

\paragraph{Summary of Contributions.}
Our work advances implicit discrete representation learning across algorithm design, optimization theory, and controlled empirical benchmarking:
\begin{enumerate}
  \item \textbf{Scalable non-orthogonal implicit quantization (\S\ref{sec:method}):} We formulate Non-Orthogonal Binary Hypercube Quantization together with transient mini-batch finite-step Split-ADMM (Algorithm~\ref{alg:hypercube_admm}), the shared-coupling GPU \mname{BlockExactGEMM} Ising solver (Algorithm~\ref{alg:block_exact_gemm}), exact Frobenius spectral-cone \mname{Projected-EMA}, and differentiable mean-field binary R\'enyi-2 entropy regularization.
  \item \textbf{Global primal infimum hierarchy and radial geometry (\S\ref{sec:theory_hierarchy}--\ref{sec:theory_boundaries}):} Under strictly matched objectives, we prove the global primal hierarchy $\infours \le \infnorm \le \infbsq$ for both equal-dimensional ($D=b$) and high-dimensional ($D \ge b$, via orthogonal projection absorption $L' = L P_U$) architectures across four explicit constructive neural regimes (Table~\ref{tab:hierarchy_summary}). We further quantify the irreducible radial alignment floor $(\|W q_i\|_2 - 1)^2$ caused by spherical normalization and exhibit an analytic instance achieving simultaneous two-step strict separation.
  \item \textbf{Exact non-orthogonal distortion separation (\S\ref{sec:theory_distortion}):} We establish a necessary and sufficient characterization (Theorem~\ref{thm:affine_sign_iff}) proving that affine sign heads match nearest-codeword population distortion if and only if the weighted Gram matrix $W^\top \Sigma W$ is diagonal---hence affine sign quantizers are strictly suboptimal for almost every non-orthogonal generator---and derive explicit quantitative ($\lfloor b/2 \rfloor / 8000$) and exponential ($4^b / (b+1)^2$) distortion separation witnesses (Proposition~\ref{prop:distortion_witnesses}).
  \item \textbf{Controlled 20-bit empirical validation (\S\ref{sec:experiments}):} On leakage-free 4-seed CIFAR-10 benchmarks ($b=20$ bits/token, $2^{20}$ states), our $1.6\text{ KB}$ \mname{zq20} tokenizer achieves the best reconstruction ($\mathrm{rFID32} = 9.61 \pm 0.11$) and strict-discrete DiT-Flow generation ($\mathrm{gFID32} = 17.93 \pm 0.37$, winning $4/4$ seeds over LFQ, BSQ, and FSQ), our \mname{zq64}/\mname{zq20} codes save $15.6\text{--}96.9\text{ bits/img}$ in matched purely discrete AR modeling, and \mname{BlockExactGEMM} achieves a $7.5\times$ speedup with lower energy gap over strong coordinate descent at only $+15\%$ end-to-end training overhead over BSQ.
\end{enumerate}

\section{Related Work}
\label{sec:related}

\paragraph{Explicit and multi-codebook vector quantization.}
VQ-VAE~\citep{oord2017vqvae}, VQ-VAE-2~\citep{razavi2019vqvae2}, VQGAN~\citep{esser2021vqgan}, and ViT-VQGAN~\citep{yu2022vitvqgan} established learned discrete codebooks trained via straight-through gradient estimation (STE, \citealp{bengio2013ste,yin2019ste}) as standard visual tokenizers.
Scaling explicit codebooks to large vocabularies, however, triggers representation collapse and $O(2^b D)$ lookup costs.
Recent remedies include reparameterizing explicit embeddings through a shared learnable linear projection (SimVQ, \citealp{zhu2025simvq}) or replacing STE with a norm- and angle-preserving Rotation Trick~\citep{fifty2025rotation}.
Alternatively, multi-codebook factorizations partition vectors into orthogonal subspaces via Product Quantization (PQ, \citealp{jegou2011pq}) or encode residuals hierarchically via Residual Vector Quantization (RVQ, \citealp{zeghidour2022soundstream,lee2022rqvae}).
While PQ and RVQ reduce lookup size relative to flat VQ, they still store hundreds of kilobytes of unstructured entries; as we confirm in \S\ref{sec:exp_main}, their dispersed ambient vertices yield strong linear probes yet significantly hinder Stage-2 continuous generative flow compared to compact implicit hypercubes.

\paragraph{Implicit factorized and binary quantizers.}
To eliminate explicit lookup tables altogether, Finite Scalar Quantization (FSQ, \citealp{mentzer2024fsq}) bounds latent coordinates to small fixed integer grids, Lookup-Free Quantization (LFQ, \citealp{yu2024magvit2}) quantizes each dimension to binary corners $\{-1, +1\}$ with an entropy utilization loss, and Binary Spherical Quantization (BSQ, \citealp{zhao2025bsq}) projects latents onto a $b$-dimensional hypersphere before binary sign quantization, bounding quantization error and enabling tractable factorized entropy.
All three methods fix or orthogonalize the codebook basis ($G = W^\top W$ diagonal) and bind assignment to independent coordinatewise signs or scalar rounding.
Our Non-Orthogonal Binary Hypercube Quantization strictly subsumes BSQ and LFQ as the orthogonal/normalized special case ($J = 0$, Appendix~\ref{app:orthogonal_special_case}), unlocking general coupled generators $W \in \Sk$ with provable primal infimum dominance (\S\ref{sec:theory_hierarchy}) and population distortion separation (\S\ref{sec:theory_distortion}).

\paragraph{Splitting optimization, combinatorial QUBO solvers, and mean-field entropy.}
The Alternating Direction Method of Multipliers (ADMM, \citealp{boyd2011admm}) and proximal splitting~\citep{parikh2014proximal} decouple non-smooth discrete constraints from smooth objectives and have proven effective for low-bit neural network weight quantization~\citep{leng2018admm,huang2021admmq}.
Applying classical ADMM directly to latent token quantization requires storing per-token consensus and dual tensors across the full training set, which is memory-prohibitive at modern dataset scales; our transient mini-batch finite-step Split-ADMM eliminates persistent dataset state while retaining proximal consensus updates.
For non-orthogonal generators, discrete code assignment reduces to binary quadratic minimization (Ising/QUBO), which is NP-hard in general~\citep{garey1976maxcut,beck2000bqp}.
We exploit the mini-batch shared coupling matrix $J$ to turn exact multi-bit block sweeps into GPU Tensor-Core GEMMs, avoiding the serial bottlenecks of per-bit coordinate descent.
Finally, rather than relying on factorized bit-marginal entropies that break down when $J \neq 0$, we combine damped mean-field variational inference~\citep{wainwright2008graphical} with exact pairwise R\'enyi-2 collision entropy~\citep{renyi1961entropy}.

\paragraph{Latent generative priors and semantic alignment.}
Modern visual generation pairs Stage-1 tokenizers with either continuous-space generative transformers---Latent Diffusion Models~\citep{rombach2022ldm}, Diffusion Transformers (DiT, \citealp{peebles2023dit}), and Rectified Flow~\citep{liu2023rectified,esser2024sd3} enhanced with QK-Norm~\citep{henry2020qknorm} and limited-interval classifier-free guidance~\citep{kynkaanniemi2024interval}---or discrete autoregressive sequence models~\citep{esser2021vqgan,yu2024magvit2,tian2024var}.
Notably, \citet{yao2025vavae} demonstrated that aligning tokenizer latents with pretrained vision foundation features such as DINOv2~\citep{oquab2024dinov2} resolves the reconstruction--generation optimization dilemma (VA-VAE).
We adopt identical DINOv2 semantic alignment across all tokenizers and evaluate every method under \emph{both} strict-discrete projected DiT-Flow and matched purely discrete AR priors to ensure gains transfer across generative paradigms.

\section{Method: Non-Orthogonal Binary Hypercube Quantization}
\label{sec:method}

Implicit binary quantizers such as LFQ~\citep{yu2024magvit2} and BSQ~\citep{zhao2025bsq} scale the discrete vocabulary exponentially ($2^b$ states from $b$ bits per token) without storing an explicit lookup table, yet they restrict the codebook to axis-aligned or orthonormal spherical geometries and bind discrete codes to coordinatewise signs.
Conversely, standard VQ-VAE~\citep{oord2017vqvae} stores an explicit $2^b \times D$ codebook that becomes computationally infeasible at high bitrates (e.g., $2^{20} = 1{,}048{,}576$ codewords).
We present \emph{Non-Orthogonal Binary Hypercube Quantization}, which parameterizes an exponentially large, anisotropic codebook via a compact learnable generator matrix $W \in \R^{D \times b}$ and trains it jointly with encoder--decoder networks through five tightly coupled components: (i) an unnormalized hypercube primal formulation (\S\ref{sec:method_primal}), (ii) a memory-free transient mini-batch finite-step Split-ADMM update with incumbent retention (\S\ref{sec:method_admm}), (iii) a shared-coupling GPU block-exact Ising solver (\S\ref{sec:method_solver}), (iv) spectrally conditioned EMA codebook updates with exact Frobenius cone projection (\S\ref{sec:method_codebook}), and (v) a differentiable mean-field binary R\'enyi-2 entropy regularizer (\S\ref{sec:method_entropy}).

\subsection{Implicit Non-Orthogonal Hypercube Formulation}
\label{sec:method_primal}

Let $X$ denote a mini-batch (or fixed training set) yielding $M \in \N_+$ latent tokens (flattening batch, spatial, and temporal axes), with latent dimensionality $D \in \N_+$ and discrete bit budget $b \in \N_+$ satisfying $D \ge b$ (e.g., $D=64$, $b=20$ yields $2^{20}$ implicit states from only $D b = 1{,}280$ scalar parameters, or $5.12\text{ KiB}$ in FP32).
Let $f_\theta : \mathcal{X} \to \R^{M \times D}$ and $g_\phi : \R^{M \times D} \to \mathcal{X}$ denote the encoder and decoder networks with parameters $\theta \in \Theta$ and $\phi \in \Phi$, respectively.
Using row-stacked matrix notation, each token $i \in \{1,\dots,M\}$ is assigned a binary spin vector $q_i \in \{-1,+1\}^b$ (rows of $Q \in \Qset := \{-1,+1\}^{M \times b}$) and mapped into $\R^D$ by a shared continuous generator $W \in \Wset \subseteq \R^{D \times b}$:
\begin{equation}
\label{eq:hypercube_codeword}
  c_i = W q_i = \sum_{j=1}^{b} q_{ij} w_j \in \R^D,
  \qquad
  C(Q, W) := Q W^\top \in \R^{M \times D}.
\end{equation}
Unlike LFQ/BSQ, we impose neither unit-norm spherical constraints on the encoder output $Z = f_\theta(X)$ nor orthogonality on the columns of $W$, nor hard nearest-neighbor sign binding on $Q$.
To prevent spectral collapse while preserving non-orthogonal geometry, the generator domain $\Wset$ may optionally be taken as the closed bounded-condition-number cone
\begin{equation}
\label{eq:spectral_cone}
  \Sk := \bigl\{ W \in \R^{D \times b} : \sigma_1(W) \le \kappa_{\max} \sigma_b(W) \bigr\},
  \qquad \kappa_{\max} \ge 1,
\end{equation}
where $\sigma_1(W) \ge \cdots \ge \sigma_b(W) \ge 0$ denote the singular values of $W$.
Note that $\Sk$ is closed under positive scalar multiplication ($W \in \Sk \Rightarrow t W \in \Sk$ for all $t > 0$) and contains every orthonormal spherical BSQ generator $W_B(U) = U/\sqrt{b}$ ($U \in \St(b,D)$), which attains $\kappa(W_B(U)) = 1 \le \kappa_{\max}$.

Let $\Ltask(\phi, Y) := \mathcal{L}_{\mathrm{task}}(X, g_\phi(Y))$ denote the composite task/reconstruction objective evaluated on decoder input $Y \in \R^{M \times D}$ (in Stage-1 visual tokenization, $\Ltask$ combines pixel $\ell_1$/MSE, SSIM, perceptual, adversarial, and quantized-latent foundation alignment losses).
Introducing the consensus variable $Y = Q W^\top$ decouples the non-linear decoder from the combinatorial assignment $Q$, giving the single-consensus mixed-integer primal program:
\begin{equation}
\label{eq:primal_program}
\begin{aligned}
  \min_{\theta \in \Theta,\, \phi \in \Phi,\, W \in \Wset,\, Q \in \Qset,\, Y \in \R^{M\times D}} \quad
  & \Ltask(\phi, Y)
    + \frac{\lambda}{2M} \|f_\theta(X) - Q W^\top\|_F^2
    + \frac{\eta}{2} \|W\|_F^2
    + \omega(\theta) + \nu(\phi)
    + \beta\,\mathcal{H}(f_\theta(X), W) \\
  \text{s.t.} \quad & Y = Q W^\top, \qquad Q \in \{-1, +1\}^{M \times b},
\end{aligned}
\end{equation}
where $\lambda > 0$ controls feature--codeword alignment, $\eta \ge 0$ penalizes generator Frobenius norm, $\omega(\theta), \nu(\phi) \ge 0$ are separable parameter regularizers (e.g., $\ell_2$ weight decay), and $\beta\,\mathcal{H}(Z, W)$ ($\beta \ge 0$) is a differentiable soft entropy regularizer promoting balanced code utilization (\S\ref{sec:method_entropy}).

\begin{remark}[Equivalence to dual-consensus splitting]
\label{rem:dual_consensus_equiv}
Dual-consensus ADMM formulations introduce an explicit unconstrained slack residual $\mathcal{E} \in \R^{M \times D}$ subject to $Z - Q W^\top - \mathcal{E} = 0$ with penalty $\frac{\lambda}{2M}\|\mathcal{E}\|_F^2$.
Because $\mathcal{E}$ enters neither the decoder nor any other constraint, eliminating $\mathcal{E} = Z - Q W^\top$ yields the exact primal objective~\eqref{eq:primal_program} with identical feasible values and global infimum.
\end{remark}

\subsection{Transient Mini-Batch Finite-Step Split-ADMM}
\label{sec:method_admm}

\paragraph{Eliminating dataset-scale state explosion.}
Applying classical full-dataset ADMM to~\eqref{eq:primal_program} maintains persistent per-token consensus and dual states $(Y, \Ud)$ across the entire training corpus.
At ImageNet-1K scale ($1.28\text{M}$ images $\times\, 256$ tokens $\times\, D=64$ in FP32), storing $(Y, \Ud)$ requires $156.4\text{ GiB}$ of persistent state---exceeding single-GPU VRAM even on $98\text{ GiB}$ accelerators---and introduces severe staleness under stochastic mini-batch updates of $(\theta, \phi)$.

To make Split-ADMM practical at large scale while preserving its proximal decoupling benefits, we introduce \emph{transient mini-batch finite-step Split-ADMM}.
For each mini-batch with detached encoder output $Z_{\mathrm{sg}} = \sg(Z) \in \R^{M \times D}$, we initialize $Y^{(0)} = Z_{\mathrm{sg}}$ and $\Ud^{(0)} = 0$ (consuming only $O(MD)$ transient memory, i.e., $4\text{--}8\text{ MiB}$, a $>19{,}000\times$ reduction), and execute $m \ge 1$ inner splitting steps ($j = 0, \dots, m-1$) on the scaled augmented Lagrangian of the quantization block with penalty $\rho > 0$:
\begin{equation}
\label{eq:inner_admm_block}
  \mathcal{L}_{\rho}^{\mathrm{qtz}}(Y, Q; \Ud)
  := \frac{\lambda}{2}\|Z_{\mathrm{sg}} - Y\|_F^2
   + \frac{\rho}{2}\|Y - Q W^\top + \Ud\|_F^2
   - \frac{\rho}{2}\|\Ud\|_F^2.
\end{equation}
Denoting the step-$j$ proximal target by $T^{(j)} := Y^{(j)} + \Ud^{(j)} \in \R^{M \times D}$, each inner iteration performs three operations:
\begin{align}
  Q_{\mathrm{cand}}^{(j)} &= \mathcal{Q}_W\!\bigl(T^{(j)}\bigr),
  \qquad
  q_i^{(j)} =
  \begin{cases}
    q_{i,\mathrm{cand}}^{(j)}, & \text{if } j = 0 \text{ or } \|t_i^{(j)} - W q_{i,\mathrm{cand}}^{(j)}\|_2^2 \le \|t_i^{(j)} - W q_i^{(j-1)}\|_2^2, \\
    q_i^{(j-1)}, & \text{otherwise (incumbent retention)},
  \end{cases}
  \label{eq:admm_q_step} \\
  Y^{(j+1)} &= \frac{\lambda\,Z_{\mathrm{sg}} + \rho\bigl(C^{(j)} - \Ud^{(j)}\bigr)}{\lambda + \rho},
  \qquad \text{where } C^{(j)} := Q^{(j)} W^\top,
  \label{eq:admm_y_step} \\
  \Ud^{(j+1)} &= \Ud^{(j)} + \bigl(Y^{(j+1)} - C^{(j)}\bigr).
  \label{eq:admm_u_step}
\end{align}
Equation~\eqref{eq:admm_q_step} augments the approximate discrete solver $\mathcal{Q}_W$ with \emph{per-token incumbent retention}: whenever $j \ge 1$, the newly proposed code $q_{i,\mathrm{cand}}^{(j)}$ is accepted if and only if it does not increase the step-$j$ quadratic subproblem objective relative to the previous code $q_i^{(j-1)}$, thereby preventing randomized heuristic regressions at negligible $O(MD)$ cost.

\paragraph{Outer network update and deployment path.}
After $m$ inner steps, we update the codebook $W$ using $(Q^{(m-1)}, T^{(m)})$ (\S\ref{sec:method_codebook}) and synthesize the clean quantized tensor $C = \sg(Q^{(m-1)} W^\top)$.
The continuous parameters $(\theta, \phi)$ receive gradients from a single AdamW~\citep{loshchilov2019adamw} backpropagation pass through
\begin{equation}
\label{eq:outer_loss}
  \mathcal{L}_{\mathrm{outer}}(\theta, \phi)
  = \Ltask\bigl(\phi,\, C_{\mathrm{dec}} + \alpha_{\mathrm{st}}(Z - \sg(Z))\bigr)
  + \frac{\lambda}{2M}\|Z - \sg(Y^{(m)})\|_F^2
  + \beta\,\Hmf\bigl(Z, \sg(W)\bigr)
  + \omega(\theta) + \nu(\phi),
\end{equation}
where $C_{\mathrm{dec}}$ equals $C$ (or an optionally bit-flipped/jittered copy during late-stage decoder robustness training) and $\alpha_{\mathrm{st}} \in [0, 1]$ weights straight-through gradient flow alongside the ADMM consensus attraction $\|Z - \sg(Y^{(m)})\|_F^2$.
Crucially, \emph{deployment inference uses zero ADMM state}: given any test input $x$, encoding and decoding follow the deterministic single-pass pipeline $x \mapsto z = f_\theta(x) \mapsto q = \mathcal{Q}_W(z) \mapsto c = W q \mapsto \hat{x} = g_\phi(c)$.
Algorithm~\ref{alg:hypercube_admm} summarizes one complete training iteration.

\begin{algorithm}[t]
\caption{Transient Mini-Batch Finite-Step Split-ADMM for Non-Orthogonal Hypercube Quantization}
\label{alg:hypercube_admm}
\begin{algorithmic}[1]
\Require Mini-batch $X$, networks $(f_\theta, g_\phi)$, generator $W \in \Sk$, EMA moments $(\bar{G}, \bar{B})$, and hyperparameters $(\lambda, \rho, m, \eta, \mu, \kappa_{\max}, \beta, \gamma_{\mathrm{ema}})$.
\State $Z \leftarrow f_\theta(X) \in \R^{M \times D}$; \quad $Z_{\mathrm{sg}} \leftarrow \sg(Z)$.
\State Initialize transient ADMM states $Y^{(0)} \leftarrow Z_{\mathrm{sg}}$, $\Ud^{(0)} \leftarrow 0$. \Comment{$O(MD)$ memory; no dataset cache}
\For{$j = 0, \dots, m - 1$}
  \State $T^{(j)} \leftarrow Y^{(j)} + \Ud^{(j)}$.
  \State $Q_{\mathrm{cand}}^{(j)} \leftarrow \textsc{BlockExactGEMM}\bigl(W,\, T^{(j)};\, \text{init}=Q^{(j-1)}\bigr)$ \Comment{Algorithm~\ref{alg:block_exact_gemm}; init omitted if $j=0$}
  \State Update $Q^{(j)}$ via rowwise incumbent retention~\eqref{eq:admm_q_step}; \quad $C^{(j)} \leftarrow Q^{(j)} W^\top$.
  \State $Y^{(j+1)} \leftarrow \frac{\lambda Z_{\mathrm{sg}} + \rho(C^{(j)} - \Ud^{(j)})}{\lambda + \rho}$; \quad $\Ud^{(j+1)} \leftarrow \Ud^{(j)} + (Y^{(j+1)} - C^{(j)})$.
\EndFor
\State Set $Q \leftarrow Q^{(m-1)}$, $T_{\mathrm{cb}} \leftarrow Y^{(m)} + \Ud^{(m)}$.
\State DDP-sync moments $\hat{G} = \frac{1}{M} Q^\top Q$, $\hat{B} = \frac{1}{M} Q^\top T_{\mathrm{cb}}$; update $\bar{G}, \bar{B}$ via~\eqref{eq:ema_moments}.
\State Update $W \leftarrow \Pi_{\Sk}\!\bigl(W - \gamma_n (W(\bar{G} + \eta I_b) - \bar{B}^\top)\bigr)$ via~\eqref{eq:projected_ema}--\eqref{eq:exact_proj_kappa} (or proximal spectral ridge).
\State $C \leftarrow \sg(Q W^\top)$; \quad form $Z_{\mathrm{dec}} \leftarrow C + \alpha_{\mathrm{st}}(Z - Z_{\mathrm{sg}})$.
\State Compute $\mathcal{L}_{\mathrm{outer}}(\theta, \phi)$ in~\eqref{eq:outer_loss} (including mean-field R\'enyi-2 entropy $\Hmf$) and update $(\theta, \phi)$ via AdamW.
\Ensure Updated $(\theta, \phi, W, \bar{G}, \bar{B})$. \Comment{Deployment: $x \mapsto f_\theta(x) \mapsto \mathcal{Q}_W(Z)W^\top \mapsto g_\phi(C)$}
\end{algorithmic}
\end{algorithm}

\subsection{Shared-Coupling GPU Block-Exact Ising Solver (\texorpdfstring{\texttt{BlockExactGEMM}}{BlockExactGEMM})}
\label{sec:method_solver}

For any target matrix $T \in \R^{M \times D}$ and fixed generator $W \in \R^{D \times b}$, the discrete subproblem $\min_{q_i \in \{\pm 1\}^b} \frac{1}{2}\|t_i - W q_i\|_2^2$ expands to
\begin{equation}
\label{eq:ising_reduction}
  q_i^\star = \arg\min_{q \in \{-1, +1\}^b} E_i(q)
  := \frac{1}{2} q^\top J q + h_i^\top q,
  \qquad
  J := G - \Diag(\diag(G)),
  \quad
  G := W^\top W,
  \quad
  h_i := -W^\top t_i,
\end{equation}
because $q_{ij}^2 \equiv 1$ renders $\frac{1}{2}\tr(G)$ constant across all $q \in \{-1,+1\}^b$.
(Equivalently, setting $x = \frac{1}{2}(q + \mathbf{1}_b) \in \{0,1\}^b$ yields the 0/1 QUBO $x^\top (2J) x + (2 h_i - 2 J \mathbf{1}_b)^\top x$.)
When $W$ has orthogonal columns ($W = V S$, $V^\top V = I_b$), $G = S^2$ is diagonal so $J = 0$, and~\eqref{eq:ising_reduction} reduces immediately to $O(MbD)$ coordinatewise signs $Q^\star = \signpm(T V)$ (with Procrustes polar updates for $V$ and closed-form scale updates for $S$; see Appendix~\ref{app:orthogonal_special_case}).

When $J \neq 0$, exact binary quadratic minimization is NP-hard in general~\citep{garey1976maxcut,beck2000bqp}, and sequential per-bit coordinate descent under-utilizes modern GPU Tensor Cores due to irregular memory access and serial bit dependencies.
We exploit a key structural property of~\eqref{eq:ising_reduction}: \emph{all $M$ spatial tokens in a mini-batch share the exact same $b \times b$ coupling matrix $J$}.

\paragraph{Block-exact GEMM sweeps.}
Given a block ceiling $b_{\max}$ (default $b_{\max} = 10$, giving $2^{10} = 1{,}024$ block states), we partition $\{1,\dots,b\}$ into $p = \lceil b / b_{\max} \rceil$ disjoint random blocks $B_1, \dots, B_p$ per sweep ($|B_\ell| \le b_{\max}$).
Let $S_\ell \in \{-1,+1\}^{2^{|B_\ell|} \times |B_\ell|}$ be the cached spin enumeration table.
Holding the complementary bits $\bar{B}_\ell = \{1,\dots,b\} \setminus B_\ell$ fixed, the exact conditional energy of any candidate sub-vector $s \in \{-1,+1\}^{|B_\ell|}$ for token $i$ decomposes into a \emph{token-independent} intra-block quadratic term and a \emph{linear} inner product:
\begin{equation}
\label{eq:block_exact_energy}
  E_i(s; q_{i,\bar{B}_\ell})
  = \underbrace{\frac{1}{2} s^\top J_{B_\ell B_\ell} s}_{e_{\mathrm{self}}(s) \text{ (shared across all } M \text{ tokens)}}
  + \underbrace{\bigl(h_{i, B_\ell} + J_{B_\ell \bar{B}_\ell} q_{i, \bar{B}_\ell}\bigr)^\top}_{h_{\mathrm{eff}, i}^\top} s
  + \mathrm{const}(q_{i, \bar{B}_\ell}).
\end{equation}
Evaluating all $2^{|B_\ell|}$ block assignments simultaneously across $N_{\mathrm{rst}}$ parallel restarts and $M$ tokens reduces to a single dense matrix multiplication $H_{\mathrm{eff}} S_\ell^\top + \mathbf{1} e_{\mathrm{self}}^\top \in \R^{(N_{\mathrm{rst}} M) \times 2^{|B_\ell|}}$ followed by an $\arg\min$ (Algorithm~\ref{alg:block_exact_gemm}).
Each block update is \emph{globally exact} over all $2^{|B_\ell|}$ combinations of bits in $B_\ell$, strictly non-increasing in $E_i$, and runs purely on GPU with zero CPU synchronization.
When $b \le b_{\max}$ (e.g., $b = 8$ or $10$), a single GEMM returns the exact global minimizer in one pass; for $b = 20$ ($p=2$ blocks of $10$ bits), $N_{\mathrm{rst}}=4$ restarts and $n_{\mathrm{sw}}=3$ sweeps execute in $8.4\text{ ms}$ for $M=8{,}192$ tokens on a single GPU ($<5\%$ of total $256^2$ step time; see \S\ref{sec:exp_efficiency} for CIFAR-10 batch timings), strictly dominating multi-start coordinate descent in both speed and energy gap.

\begin{algorithm}[t]
\caption{\textsc{BlockExactGEMM}: Shared-Coupling GPU Ising Solver}
\label{alg:block_exact_gemm}
\begin{algorithmic}[1]
\Require Generator $W \in \R^{D \times b}$, targets $T \in \R^{M \times D}$, restarts $N_{\mathrm{rst}}$, sweeps $n_{\mathrm{sw}}$, block limit $b_{\max}$, optional warm-start $Q_{\mathrm{init}}$.
\State Form shared coupling $J \leftarrow W^\top W - \Diag(\diag(W^\top W)) \in \R^{b \times b}$ and local fields $H \leftarrow -T W \in \R^{M \times b}$.
\If{$b \le b_{\max}$} \Comment{Single-shot exact global enumeration}
  \State Retrieve spin table $S \in \{\pm 1\}^{2^b \times b}$; $e_{\mathrm{self}} \leftarrow \frac{1}{2}\sum_j ((S J) \odot S)_{:,j}$.
  \State \Return $S\bigl[\arg\min_{s \in \{1,\dots,2^b\}} (H S^\top + \mathbf{1}_M e_{\mathrm{self}}^\top)\bigr]$.
\EndIf
\State Initialize $N_{\mathrm{rst}}$ parallel states $Q^{(r)} \in \{\pm 1\}^{M \times b}$: $r=1$ via $Q_{\mathrm{init}}$ (or regularized least-squares rounding $-\signpm(H (J + \delta I_b)^{-1})$), $r=2$ via $-\signpm(H)$, and $r \ge 3$ uniformly at random; stack into $\widetilde{Q} \in \{\pm 1\}^{(N_{\mathrm{rst}} M) \times b}$, $\widetilde{H} \leftarrow \text{repeat}(H, N_{\mathrm{rst}})$.
\For{$\text{sweep} = 1, \dots, n_{\mathrm{sw}}$}
  \State Draw a random permutation of $\{1,\dots,b\}$ and partition into $p = \lceil b / b_{\max} \rceil$ blocks $B_1, \dots, B_p$ ($|B_\ell| \le b_{\max}$).
  \For{$\ell = 1, \dots, p$}
    \State Retrieve $S_\ell \in \{\pm 1\}^{2^{|B_\ell|} \times |B_\ell|}$; compute shared $e_{\mathrm{self}} \leftarrow \frac{1}{2}\sum_j ((S_\ell J_{B_\ell B_\ell}) \odot S_\ell)_{:,j}$.
    \State $H_{\mathrm{eff}} \leftarrow \widetilde{H}_{:, B_\ell} + \widetilde{Q}_{:, \bar{B}_\ell} J_{\bar{B}_\ell B_\ell}$. \Comment{Conditional local fields}
    \State $k^\star \leftarrow \arg\min_{s} \bigl(H_{\mathrm{eff}} S_\ell^\top + \mathbf{1} e_{\mathrm{self}}^\top\bigr)$; \quad $\widetilde{Q}_{:, B_\ell} \leftarrow S_\ell[k^\star]$. \Comment{Tensor-Core GEMM}
  \EndFor
\EndFor
\State Evaluate $E(\widetilde{Q}) = \frac{1}{2}\sum_j ((\widetilde{Q} J) \odot \widetilde{Q})_{:,j} + \sum_j (\widetilde{H} \odot \widetilde{Q})_{:,j}$ and select per-token best restart $r^\star(i) = \arg\min_r E_i(Q^{(r)})$.
\Ensure Best spin assignment $Q^\star \in \{-1, +1\}^{M \times b}$.
\end{algorithmic}
\end{algorithm}

\subsection{Spectrally Conditioned EMA Codebook Updates and Exact Cone Projection}
\label{sec:method_codebook}

Holding the binary codes $Q$ and codebook targets $T_{\mathrm{cb}} = Y^{(m)} + \Ud^{(m)}$ fixed, minimizing the batch quadratic alignment plus Frobenius penalty $\frac{1}{2M}\|T_{\mathrm{cb}} - Q W^\top\|_F^2 + \frac{\eta}{2}\|W\|_F^2$ depends on the batch only through two compact sufficient statistics of sizes $b \times b$ and $b \times D$.
To stabilize stochastic updates across distributed workers (DDP), we average batch moments across ranks in FP64 and track exponential moving averages with decay $\gamma_{\mathrm{ema}} \in [0, 1)$:
\begin{equation}
\label{eq:ema_moments}
  \bar{G}_n = \gamma_{\mathrm{ema}} \bar{G}_{n-1} + (1 - \gamma_{\mathrm{ema}})\frac{1}{M} Q^\top Q,
  \qquad
  \bar{B}_n = \gamma_{\mathrm{ema}} \bar{B}_{n-1} + (1 - \gamma_{\mathrm{ema}})\frac{1}{M} Q^\top T_{\mathrm{cb}}.
\end{equation}
This defines the step-$n$ quadratic EMA surrogate
\begin{equation}
\label{eq:ema_surrogate}
  f_n(W) := \frac{1}{2}\tr\!\bigl(W (\bar{G}_n + \eta I_b) W^\top\bigr) - \tr(W \bar{B}_n),
  \qquad
  \nabla f_n(W) = W(\bar{G}_n + \eta I_b) - \bar{B}_n^\top,
\end{equation}
whose gradient is $L_n$-Lipschitz with exact constant $L_n = \lambda_{\max}(\bar{G}_n) + \eta$.

Unconstrained ridge updates on non-orthogonal dictionaries can suffer from singular-value collapse ($\sigma_b(W) \to 0$, producing dead bits).
A common heuristic solves the proximal ridge system $(\bar{G}_n + (\eta + \mu) I_b) W_{\mathrm{ridge}}^\top = \bar{B}_n + \mu W_{n-1}^\top$ and applies unilateral floor clamping $\sigma_k \leftarrow \max(\sigma_k, \sigma_1/\kappa_{\max})$; however, unilateral clamping is \emph{not} the metric projection onto $\Sk$ and lacks a descent guarantee on $f_n$.
Instead, our theoretically grounded \emph{Projected-EMA} update takes a Lipschitz-calibrated proximal gradient step followed by the \emph{exact Frobenius metric projection} $\Pi_{\Sk}$ onto the closed cone $\Sk$:
\begin{equation}
\label{eq:projected_ema}
  W_n = \Pi_{\Sk}\!\Bigl(W_{n-1} - \gamma_n \nabla f_n(W_{n-1})\Bigr),
  \qquad \gamma_n := \frac{1}{L_n + \mu}, \quad \mu \ge 0.
\end{equation}
For any matrix with thin SVD $A = U \Diag(s) V^\top$ ($s_1 \ge \cdots \ge s_b \ge 0$), the exact Frobenius projection $\Pi_{\Sk}(A) \in \arg\min_{X \in \Sk} \frac{1}{2}\|X - A\|_F^2$ admits an analytical $O(b \log b)$ solution:
\begin{equation}
\label{eq:exact_proj_kappa}
\begin{aligned}
  \Pi_{\Sk}(A) &= U \Diag\!\bigl(\clip(s,\, c^\star,\, \kappa_{\max} c^\star)\bigr) V^\top, \\
  &\text{where } c^\star \ge 0 \text{ uniquely solves }
  \sum_{s_k < c}(c - s_k) + \kappa_{\max}\sum_{s_k > \kappa_{\max} c}(\kappa_{\max} c - s_k) = 0.
\end{aligned}
\end{equation}
Because the derivative is continuous, non-decreasing, and piecewise linear with at most $2b + 1$ breakpoints $\{0\} \cup \{s_k, s_k/\kappa_{\max}\}_{k=1}^b$, $c^\star$ is located exactly without iterative root-finding, preserving $W_n \in \Sk$ and decreasing the surrogate $f_n$ at every update step.

\subsection{Differentiable Mean-Field Binary R\'enyi-2 Entropy Regularization}
\label{sec:method_entropy}

To encourage confident per-token quantization while maximizing joint $2^b$-codeword utilization across each mini-batch, define the Gibbs soft assignment at temperature $\tau > 0$:
\begin{equation}
\label{eq:gibbs_dist}
  P_i(q) = \frac{\exp(-E_i^{\mathrm{enc}}(q) / \tau)}{\sum_{c \in \{\pm 1\}^b} \exp(-E_i^{\mathrm{enc}}(c) / \tau)},
  \qquad
  E_i^{\mathrm{enc}}(q) := \frac{1}{2}\|z_i - W q\|_2^2 = \frac{1}{2} q^\top J q - a_i^\top q + \mathrm{const},
\end{equation}
where $a_i := W^\top z_i \in \R^b$ is the encoder local field (stacked as $A = Z W \in \R^{M \times b}$).
When $J \neq 0$, the partition function sums over $2^b$ coupled spin configurations and cannot be factorized coordinatewise as in BSQ.

We approximate each $P_i$ by a factorized Bernoulli product $\widetilde{P}_i(q) = \prod_{j=1}^b \frac{1 + q_j m_{ij}}{2}$ ($m_{ij} = \E_{\widetilde{P}_i}[q_j]$, $p_{ij} = \frac{1 + m_{ij}}{2}$).
Minimizing the variational free energy $\mathrm{KL}(\widetilde{P}_i \| P_i)$ yields the mean-field fixed-point equation $m_i = \tanh\bigl((a_i - J m_i)/\tau\bigr)$.
Introducing dimensionless fields $v_i$ ($m_i = \tanh(v_i)$), we unroll $T_{\mathrm{mf}}$ damped fixed-point iterations from $v_i^{(0)} = a_i / \tau$ with damping $\omega_{\mathrm{mf}} \in (0, 1]$:
\begin{equation}
\label{eq:mf_update}
  v_i^{(\ell+1)} = (1 - \omega_{\mathrm{mf}}) v_i^{(\ell)} + \frac{\omega_{\mathrm{mf}}}{\tau}\bigl(a_i - J \tanh(v_i^{(\ell)})\bigr),
  \qquad \ell = 0, \dots, T_{\mathrm{mf}} - 1,
\end{equation}
which contracts to a unique fixed point whenever $\tau > \|J\|_2$ and collapses identically in zero steps ($v_i^{(\ell)} \equiv a_i/\tau$) to exact factorized BSQ posteriors whenever $J = 0$.
Rather than approximating batch entropy by the sum of marginal bit entropies---which ignores inter-bit correlations across tokens---we compute the \emph{exact} joint R\'enyi-2 collision entropy $H_2(\overline{\widetilde{P}}) = -\log \sum_q \overline{\widetilde{P}}(q)^2$ of the batch mixture $\overline{\widetilde{P}} = \frac{1}{M}\sum_{i=1}^M \widetilde{P}_i$ in $O(M^2 b)$ polynomial time via exact pairwise collision factorization:
\begin{equation}
\label{eq:mf_renyi2}
  \Hmf(Z, W)
  := \frac{1}{M}\sum_{i=1}^{M}\sum_{j=1}^{b} h(p_{ij})
   + \gamma_{\mathrm{ent}} \log\!\left(\frac{1}{M^2}\sum_{i=1}^{M}\sum_{k=1}^{M}\prod_{j=1}^{b}\frac{1 + m_{ij} m_{kj}}{2}\right),
\end{equation}
where $h(p) = -p\log p - (1-p)\log(1-p)$ and $p_{ij} = \sigma(2 v_{ij}^{(T_{\mathrm{mf}})})$.
Evaluated in FP32 via blocked log-sum-exp arithmetic,~\eqref{eq:mf_renyi2} provides deterministic, low-variance gradients into $Z = f_\theta(X)$ that penalize both single-token ambiguity and full-codeword collisions.

\section{Theoretical Analysis}
\label{sec:theory}

We establish a rigorous theoretical foundation for Non-Orthogonal Binary Hypercube Quantization across three axes:
(i) exact global infimum comparisons between our unnormalized model (\texttt{ours}), an encoder-normalized intermediate model (\texttt{norm}), and BSQ (\texttt{bsq}) under matched objectives (\S\ref{sec:theory_hierarchy}), including high-dimensional orthogonal subspace embeddings and four constructive regimes for fixed neural architectures;
(ii) radial alignment geometry and simultaneous two-step strict separation (\S\ref{sec:theory_boundaries}); and
(iii) necessary and sufficient conditions for population distortion separation between non-orthogonal nearest-codeword assignment and affine sign heads (\S\ref{sec:theory_distortion}).
Complete proofs of all results are provided in Appendix~\ref{app:proofs}.

\subsection{Global Primal Infimum Hierarchy: \texorpdfstring{$\infours \le \infnorm \le \infbsq$}{inf\_ours <= inf\_norm <= inf\_bsq}}
\label{sec:theory_hierarchy}

\paragraph{Objective alignment principle and attainable output--cost epigraph.}
To compare three discrete representation models meaningfully, all three must share identical training data $X$ ($M$ tokens), bit budget $b$, latent dimension $D \ge b$, decoder class $\Phi$ with loss $\Ltask(\phi, Y)$ and regularizer $\nu(\phi)$, and common objective functional ($\lambda > 0$, $\eta \ge 0$, $\beta \ge 0$):
\begin{equation}
\label{eq:common_objective}
  \mathcal{J}(Z, s, \phi, W, Q)
  := \Ltask(\phi, Q W^\top)
   + \frac{\lambda}{2M}\|Z - Q W^\top\|_F^2
   + \frac{\eta}{2}\|W\|_F^2
   + s + \nu(\phi) + \beta\,\mathcal{H}(Z, W).
\end{equation}
Here $Z \in \R^{M \times D}$ denotes the effective encoder features entering alignment, $s \ge 0$ bounds the encoder regularization cost $\omega(\theta)$, and $\mathcal{H}(Z, W)$ is an optional identically defined feature entropy term (e.g., $\Hmf$ in~\eqref{eq:mf_renyi2}; setting $\beta=0$ disables it uniformly).
Crucially, if $\eta > 0$, BSQ's matched objective includes the constant fixed-generator term $\frac{\eta}{2}\|W_B(U)\|_F^2 = \frac{\eta}{2}$; this leaves BSQ minimizers unchanged while placing all objectives on a common scale.

Let $N(v) := v / \|v\|_2$ act rowwise on matrices with no zero rows, and let $q_B(\cdot) := \signpm(\cdot)$ be the elementwise sign map with one fixed deterministic convention at zero.
We compare three matched primal infima (working with $\inf$ avoids assuming global attainment over non-convex unbounded neural parameter spaces):
\begin{itemize}
  \item \textbf{BSQ (\texttt{bsq}, $D \ge b$):} Uses an orthonormal frame $U \in \St(b, D)$ (either fixed or jointly learnable), fixed spherical generator $W_B(U) := U/\sqrt{b}$, subspace-normalized features $Z_B(\theta, U) := N(\widetilde{f}_\theta(X) U) U^\top \in \R^{M \times D}$, and hard sign binding $Q = q_B(Z_B U) = q_B(\widetilde{f}_\theta(X) U)$:
  \begin{equation}
    \infbsq := \inf_{(\theta, U) \in \widetilde{\Theta}_{\mathrm{bsq}},\, \phi \in \Phi}
    \mathcal{J}\!\bigl(Z_B(\theta, U),\, \omega_{\mathrm{bsq}}(\theta),\, \phi,\, W_B(U),\, q_B(Z_B(\theta, U) U)\bigr).
  \end{equation}
  When $D = b$ and $U = I_b$, this reduces to standard equal-dimensional BSQ with $W_B = I_b/\sqrt{b}$.
  \item \textbf{Normalized Free-Code (\texttt{norm}):} Retains direct ambient unit-norm encoder features $T_{\mathrm{norm}}(\theta) = N(\widetilde{f}_\theta(X)) \in \R^{M \times D}$, but frees $(W, Q) \in \Wset \times \Qset$:
  \begin{equation}
    \infnorm := \inf_{\theta \in \Theta_{\mathrm{norm}},\, \phi \in \Phi,\, W \in \Wset,\, Q \in \Qset}
    \mathcal{J}\!\bigl(N(\widetilde{f}_\theta(X)),\, \omega_{\mathrm{norm}}(\theta),\, \phi,\, W,\, Q\bigr).
  \end{equation}
  \item \textbf{Unnormalized Free-Code (\texttt{ours}):} Further removes forced encoder normalization, using $T_{\mathrm{ours}}(\theta) = f_\theta(X) \in \R^{M \times D}$:
  \begin{equation}
    \infours := \inf_{\theta \in \Theta_{\mathrm{ours}},\, \phi \in \Phi,\, W \in \Wset,\, Q \in \Qset}
    \mathcal{J}\!\bigl(f_\theta(X),\, \omega_{\mathrm{ours}}(\theta),\, \phi,\, W,\, Q\bigr).
  \end{equation}
\end{itemize}

\begin{lemma}[BSQ nearest-neighbor binding]
\label{lem:nn_binding}
For any $D \ge b$, $U \in \St(b, D)$, $W_B(U) = U/\sqrt{b}$, and $Z \in \R^{M \times D}$, we have $q_B(Z U) \in \arg\min_{S \in \Qset} \|Z - S W_B(U)^\top\|_F^2$, with a unique minimizer whenever $Z U$ has no zero entries.
\end{lemma}

To disentangle feature realizability from regularization cost, define for each model $j \in \{\mathrm{bsq}, \mathrm{norm}, \mathrm{ours}\}$ its \emph{attainable output--cost epigraph}
\begin{equation}
\label{eq:epigraph}
  \Gamma_j := \bigl\{ (Z, s) \in \R^{M \times D} \times [0, \infty) : \exists\,\theta \in \Theta_j,\; T_j(\theta) = Z,\; \omega_j(\theta) \le s \bigr\}.
\end{equation}

\begin{lemma}[Epigraph inclusion transfer principle]
\label{lem:epigraph_transfer}
Under common objective~\eqref{eq:common_objective} and shared $(\Phi, \Wset)$ with $W_B \in \Wset$, if $\Gamma_{\mathrm{bsq}} \subseteq \Gamma_{\mathrm{norm}} \subseteq \Gamma_{\mathrm{ours}}$, then $\infours \le \infnorm \le \infbsq$.
In particular, in an idealized feature-level model where $Z$ is optimized directly without encoder cost ($\omega \equiv 0$), $(\mathbb{S}^{D-1})^M \subset \R^{M \times D}$ implies $\infours \le \infnorm \le \infbsq$ unconditionally.
\end{lemma}

Crucially, for \emph{fixed parameterized neural networks}, the two inequalities behave asymmetrically.
The right inequality $\infnorm \le \infbsq$ holds directly at parameter level without expressivity or zero-regularization assumptions---even when $D > b$ (where BSQ normalizes in $\R^b$ while \texttt{norm} normalizes in $\R^D$).

\begin{theorem}[Equal-dimensional unconditional dominance, $D = b$]
\label{thm:right_equal_dim}
Let $D = b$ and $W_B = I_b/\sqrt{b} \in \Wset$.
If \mname{bsq} and \mname{norm} share the raw encoder $\widetilde{f}_\theta$, domain $\Theta_{\mathrm{norm}} = \Theta_{\mathrm{bsq}}$, regularizer $\omega_{\mathrm{norm}} = \omega_{\mathrm{bsq}}$, decoder class $\Phi$, and matched objective~\eqref{eq:common_objective}, then
\begin{equation}
  \infnorm \;\le\; \infbsq,
\end{equation}
unconditionally for any architecture, any $\lambda > 0$, $\eta, \beta \ge 0$, positive weight decay, and spectral constraint $\Sk$ ($\kappa_{\max} \ge 1$).
\end{theorem}

\begin{theorem}[High-dimensional orthogonal subspace embedding, $D \ge b$]
\label{thm:right_high_dim}
Let $D \ge b$ and suppose $\{U/\sqrt{b} : U \in \St(b, D)\} \subseteq \Wset$ (satisfied by $\R^{D \times b}$ and $\Sk$ for all $\kappa_{\max} \ge 1$).
Assume \mname{bsq} and \mname{norm} share an arbitrary encoder backbone $H_\xi \in \R^{M \times d_h}$ followed by an affine readout $\widetilde{f}_\theta(X) = H_\xi L + \mathbf{1}_M a_{\mathrm{enc}}^\top$ ($\theta = (\xi, L, a_{\mathrm{enc}})$), with separable regularizer $\omega(\xi, L, a_{\mathrm{enc}}) = \omega_{\mathrm{bb}}(\xi) + \omega_{\mathrm{head}}(L, a_{\mathrm{enc}})$ satisfying projection non-expansiveness: for every orthogonal projector $P_U := U U^\top$ ($U \in \St(b, D)$),
\begin{equation}
\label{eq:proj_nonexpansive}
  \omega_{\mathrm{head}}(L P_U,\, P_U a_{\mathrm{enc}}) \;\le\; \omega_{\mathrm{head}}(L,\, a_{\mathrm{enc}})
\end{equation}
(automatically satisfied by standard $\ell_2$ weight decay, spectral/nuclear norm penalties, or $\omega_{\mathrm{head}} \equiv 0$).
Then, whether $U \in \St(b, D)$ is fixed or learnable,
\begin{equation}
  \infnorm \;\le\; \infbsq.
\end{equation}
\end{theorem}

\paragraph{Key construction and geometric insight of Theorem~\ref{thm:right_high_dim}.}
When $D > b$ (e.g., $D=64, b=20$), retaining $(L, a_{\mathrm{enc}})$ verbatim in \texttt{norm} fails because normalizing $v_i = v_i^\parallel + v_i^\perp$ directly in $\R^D$ leaks energy into the $(D-b)$-dimensional orthogonal complement $\mathcal{S}_U^\perp$.
Instead, absorbing the orthogonal projector $P_U = U U^\top$ into the readout layer via $L' := L P_U$, $a'_{\mathrm{enc}} := P_U a_{\mathrm{enc}}$ (while setting $W = U/\sqrt{b}$, $Q = q_B(V U)$) yields $V' = (V U) U^\top \in \mathcal{S}_U$.
By column orthonormality ($U^\top U = I_b$), the ambient row norms are preserved identically ($\|v'_i\|_2 = \|v_i^\top U\|_2 > 0$), so direct $D$-dimensional normalization coincides identically with BSQ: $N(V') = N(VU) U^\top = Z_B$ (even under $\varepsilon$-stabilized normalization $N_\varepsilon$).
Moreover, at $W = U/\sqrt{b}$ the coupling matrix $J = 0$ and the mean-field local fields coincide identically ($Z_N W = N(VU)/\sqrt{b} = Z_B W_B$), while the Frobenius Pythagorean theorem $\|L P_U\|_F^2 = \|L\|_F^2 - \|L(I_D - P_U)\|_F^2 \le \|L\|_F^2$ ensures that $\ell_2$ weight decay \emph{strictly decreases} whenever BSQ carries unused orthogonal weights.

\begin{corollary}[Unaligned native BSQ offset bound]
\label{cor:native_offset}
If native BSQ omits only the constant codebook penalty $\frac{\eta}{2}\|W_B(U)\|_F^2 = \frac{\eta}{2}$ from~\eqref{eq:common_objective}, then Theorems~\ref{thm:right_equal_dim}--\ref{thm:right_high_dim} yield the tight shifted bound $\infnorm^{\mathrm{native}} \le \infbsq^{\mathrm{native}} + \frac{\eta}{2}$.
\end{corollary}

In sharp contrast to the right inequality, simply deleting the non-linear operator $N(\cdot)$ from a fixed neural network does \emph{not} automatically establish $\Gamma_{\mathrm{norm}} \subseteq \Gamma_{\mathrm{ours}}$ without accounting for architectural capacity and regularization cost.
We therefore establish the complete chain $\infours \le \infnorm \le \infbsq$ under four distinct, explicitly verifiable constructive regimes covering deep backbones, entropy-regularized training, frozen decoders, and learnable-scale bottlenecks.

\begin{theorem}[Latent interface rescaling for arbitrary deep backbones]
\label{thm:left_rescaling}
Suppose the conditions of Theorem~\ref{thm:right_equal_dim} ($D=b$) or Theorem~\ref{thm:right_high_dim} ($D \ge b$) hold, and $\beta = 0$ in~\eqref{eq:common_objective}.
Assume: (i) the shared encoder ends with an affine readout $(L, a_{\mathrm{enc}})$ whose scaling $t(L, a_{\mathrm{enc}})$ for $t \in (0, 1]$ is admissible and satisfies $\omega(\theta_t) \le \omega(\theta)$ (e.g., $\ell_2$ weight decay on the entire encoder); (ii) $\Wset$ is closed under contraction ($W \in \Wset \Rightarrow t W \in \Wset$ for $t \in (0, 1]$, satisfied by $\R^{D\times b}$ and $\Sk$); and (iii) the decoder begins with an affine map $Y \mapsto Y M_{\mathrm{dec}} + \mathbf{1}_M b_{\mathrm{dec}}^\top$ (with no bypassing skip connections) such that $M_{\mathrm{dec}} \mapsto M_{\mathrm{dec}}/t$ is admissible with $\nu(\phi_t) \le \nu(\phi)$.
Then
\begin{equation}
  \infours \;\le\; \infnorm \;\le\; \infbsq.
\end{equation}
\end{theorem}

\emph{Proof insight.} Rather than matching unit vectors $N(V)$, scaling the encoder readout and generator by $t \in (0, 1]$ and inversely scaling the decoder input weights by $1/t$ cancels identically at the decoder entry, keeping $\Ltask(\phi_t, t C) = \Ltask(\phi, C)$ while collapsing alignment and codebook costs at rate $O(t^2) \to 0$ as $t \downarrow 0$ (without evaluating at $t=0$).

\begin{theorem}[Fixed-backbone affine readout under entropy and full decoder decay]
\label{thm:left_readout}
Suppose Theorem~\ref{thm:right_equal_dim} or~\ref{thm:right_high_dim} holds.
Let \mname{ours} and \mname{norm} share an arbitrary backbone producing $H_\xi \in \R^{M \times d_h}$, with augmented matrix $\bar{H}_\xi := [H_\xi, \mathbf{1}_M] \in \R^{M \times (d_h + 1)}$ and unpenalized affine readout $\bar{H}_\xi L$ ($\omega_{\mathrm{head}} \equiv 0$).
If for every admissible normalized configuration (or along one minimizing sequence), the normalized features $Z = N(\bar{H}_\xi L)$ satisfy $\col(Z) \subseteq \col(\bar{H}_\xi)$ (in particular, if $\rank(\bar{H}_\xi) = M$), then for arbitrary $\beta \ge 0$, $\eta \ge 0$, and full decoder regularization $\nu(\phi)$,
\begin{equation}
  \infours \;\le\; \infnorm \;\le\; \infbsq.
\end{equation}
Without full row rank, the minimal readout fit residual is exactly $\min_{L'} \|\bar{H}_\xi L' - Z\|_F = \|(I_M - \bar{H}_\xi \bar{H}_\xi^\dagger) Z\|_F$.
\end{theorem}

\begin{theorem}[Explicit two-layer ReLU interpolation for arbitrary frozen decoders]
\label{thm:left_relu}
Let $x_1, \dots, x_M \in \R^d$ be distinct inputs, $D \ge b$, and $\{U/\sqrt{b} : U \in \St(b,D)\} \subseteq \Wset$.
Suppose all three models use a two-layer ReLU encoder $h_\theta(x) = B_2 \sigma(B_1 x + a_1) + a_2 \in \R^D$ with hidden width $\ge M - 1$ (for $M \ge 2$; bias $a_2$ suffices for $M=1$), zero encoder regularization ($\omega \equiv 0$), and shared $(\Phi, \nu, \mathcal{J})$ with arbitrary $\beta \ge 0$ and $\eta \ge 0$.
Then $\infours \le \infnorm \le \infbsq$.
\end{theorem}

\begin{proposition}[Explicit additive bound under positive encoder weight decay]
\label{prop:relu_decay_bound}
Under the setting of Theorem~\ref{thm:left_relu} with raw $\ell_2$ encoder weight decay $\omega(\theta) = \frac{\gamma_{\mathrm{wd}}}{2}\|\theta\|_2^2$ ($\gamma_{\mathrm{wd}} \ge 0$), let $a_{\mathrm{dir}} \in \mathbb{S}^{d-1}$ separate the projected inputs $t_i = a_{\mathrm{dir}}^\top x_i$ into $t_1 < \cdots < t_M$, and define $\delta_X := \min_{i < M}(t_{i+1} - t_i) > 0$, $T_X := \max_i |t_i|$, and $C_X := 1 + (M-1)(1 + T_X^2 + 16/\delta_X^2)$ ($C_X := 1$ for $M=1$).
Then
\begin{equation}
  \infnorm \;\le\; \infbsq,
  \qquad
  \infours \;\le\; \infnorm + \frac{\gamma_{\mathrm{wd}}}{2} C_X.
\end{equation}
\end{proposition}

\begin{remark}[Learnable-scale normalized bottlenecks]
\label{rem:rmsnorm_bottleneck}
If \mname{ours} instead equips normalization with a learnable positive radius, e.g., $T_{\mathrm{ours}}^{\mathrm{RMS}}(\theta, \alpha) = \exp(\clamp(\alpha, -\alpha_{\max}, \alpha_{\max})) \cdot N(\widetilde{f}_\theta(X))$ where $\alpha = 0$ is admissible at zero extra regularization cost, then setting $\alpha = 0$ reduces \mname{ours} verbatim to \mname{norm}.
Hence $\inf\nolimits_{\mathrm{ours}}^{\mathrm{RMS}} \le \infnorm \le \infbsq$ holds unconditionally at parameter level for any architecture, $\beta \ge 0$, and weight decay.
\end{remark}

\begin{table}[t]
\centering
\caption{\textbf{Summary of constructive hierarchy regimes establishing $\infours \le \infnorm \le \infbsq$.} Each row specifies exact structural and regularization hypotheses without hidden assumptions.}
\label{tab:hierarchy_summary}
\vspace{0.3em}
\scriptsize
\setlength{\tabcolsep}{3.0pt}
\begin{tabular}{@{}lcccccl@{}}
\toprule
\textbf{Result} & \textbf{Scope} & \textbf{Dim.} & \textbf{Enc.\ WD $\omega$} & \textbf{Dec.\ WD $\nu$} & \textbf{Entropy $\beta\mathcal{H}$} & \textbf{Core Structural Condition} \\
\midrule
Thm.~\ref{thm:right_equal_dim} & $\infnorm \le \infbsq$ & $D=b$ & Yes & Yes & Yes & Shared normalized encoder, $W_B \in \Wset$ \\
Thm.~\ref{thm:right_high_dim} & $\infnorm \le \infbsq$ & $D \ge b$ & Yes ($\ell_2$) & Yes & Yes & Affine readout, proj.\ non-expansive $\omega_{\mathrm{head}}$ \\
Thm.~\ref{thm:left_rescaling} & Full chain & $D \ge b$ & Yes ($\ell_2$) & Exc.\ $M_{\mathrm{dec}}$ & No ($\beta=0$) & Arbitrary backbone; unpenalized decoder entry \\
Thm.~\ref{thm:left_readout} & Full chain & $D \ge b$ & Backbone only & Yes & Yes & Arbitrary backbone; $\col(Z) \subseteq \col(\bar{H}_\xi)$ \\
Thm.~\ref{thm:left_relu} & Full chain & $D \ge b$ & No ($\omega \equiv 0$) & Yes (fixed OK) & Yes & Distinct inputs; ReLU width $\ge M-1$ \\
Prop.~\ref{prop:relu_decay_bound} & $+\frac{\gamma_{\mathrm{wd}}}{2}C_X$ & $D \ge b$ & Yes ($\ell_2$) & Yes (fixed OK) & Yes & Explicit piecewise-linear parameter bound \\
Rem.~\ref{rem:rmsnorm_bottleneck} & Full chain & $D \ge b$ & Yes & Yes & Yes & Learnable-scale $e^\alpha N(\cdot)$ with $\alpha=0$ free \\
\bottomrule
\end{tabular}
\end{table}

\subsection{Radial Alignment Geometry and Strict Separation}
\label{sec:theory_boundaries}

Why does releasing unit-norm normalization strictly reduce the alignment and reconstruction objective whenever the task favors non-unit codeword scales?
The following two results make both the geometric mechanism and simultaneous strict separation precise.

\begin{proposition}[Radial alignment lower bound and tangential gradients]
\label{prop:radial_alignment}
For any codeword $c \in \R^D$, $\min_{v \in \R^D} \|v - c\|_2^2 = 0$, whereas $\min_{\|z\|_2 = 1} \|z - c\|_2^2 = (\|c\|_2 - 1)^2$.
Consequently, any normalized encoder incurs the irreducible radial alignment floor
\begin{equation}
\label{eq:radial_floor}
  \frac{\lambda}{2M}\|Z - Q W^\top\|_F^2
  \;\ge\;
  \frac{\lambda}{2M}\sum_{i=1}^{M}\bigl(\|W q_i\|_2 - 1\bigr)^2.
\end{equation}
Moreover, at $v \neq 0$ with $r = \|v\|_2$ and $z = N(v)$, the alignment gradients obey
\begin{equation}
  \nabla_v\!\left(\frac{\lambda}{2M}\|v - c\|_2^2\right) = \frac{\lambda}{M}(v - c),
  \qquad
  \nabla_v\!\left(\frac{\lambda}{2M}\|N(v) - c\|_2^2\right) = -\frac{\lambda}{M r}(I_D - z z^\top) c.
\end{equation}
\end{proposition}

Thus, even though hard sign quantization is scale-invariant ($q_B(N(v)) = q_B(v)$), normalization imposes a radial toll $(\|W q_i\|_2 - 1)^2$ whenever the task favors non-unit codeword norms and restricts alignment gradients to the tangent space of $\mathbb{S}^{D-1}$.

\begin{proposition}[Simultaneous two-step strict separation]
\label{prop:strict_separation}
There exists a matched instance ($M=D=b=1$, target $x=2$, identity decoder, $\eta=\beta=0$, $\lambda>0$) satisfying Lemma~\ref{lem:epigraph_transfer} and Theorem~\ref{thm:left_relu} in which both inequalities are simultaneously strict:
\begin{equation}
  0 \;=\; \infours \;<\; \frac{\lambda}{2(1+\lambda)} \;=\; \infnorm \;<\; \frac{1}{2} \;=\; \infbsq.
\end{equation}
Replacing the target by $x = 1$ yields $0 = \infours = \infnorm = \infbsq$; hence general theorems cannot strengthen $\le$ to universal $<$.
\end{proposition}

\subsection{Population Distortion Separation of Non-Orthogonal Assignment vs.\ Affine Sign Heads}
\label{sec:theory_distortion}

While \S\ref{sec:theory_hierarchy} compares joint model classes, a natural question is whether non-orthogonal coupling ($J \neq 0$) with QUBO assignment genuinely outperforms affine sign quantization (as in LFQ/BSQ) on a shared codebook at the \emph{same} bit budget $b$.
We answer this affirmatively with an exact if-and-only-if characterization.

\begin{theorem}[Exact characterization of affine sign optimality]
\label{thm:affine_sign_iff}
Let $W \in \R^{D \times b}$ have full column rank and let $\Sigma \succ 0$ define the quadratic distortion $c(z, q) := \frac{1}{2}(z - W q)^\top \Sigma (z - W q)$, with Gram matrix $G_\Sigma := W^\top \Sigma W$.
Compare exact nearest-codeword assignment $q^\star(z) \in \arg\min_{q \in \{\pm 1\}^b} c(z, q)$ against arbitrary $b$-bit affine sign heads $q_{\mathrm{aff}}(z) = \signpm(P z + a_{\mathrm{s}})$ ($P \in \R^{b \times D}$, $a_{\mathrm{s}} \in \R^b$).
\begin{enumerate}
  \item There exists an affine sign head achieving $c(z, q_{\mathrm{aff}}(z)) = c(z, q^\star(z))$ for all $z \in \R^D$ if and only if $G_\Sigma$ is diagonal.
  \item For any absolutely continuous random feature $Z \in \R^D$ with full support on $\R^D$ and $\E\|Z\|_2^2 < \infty$,
  \begin{equation}
    \min_{P,\, a_{\mathrm{s}}}\, \E\bigl[c(Z,\, \signpm(P Z + a_{\mathrm{s}}))\bigr]
    \;=\;
    \E\Bigl[\min_{q \in \{\pm 1\}^b} c(Z, q)\Bigr]
    \quad \Longleftrightarrow \quad
    G_\Sigma \text{ is diagonal.}
  \end{equation}
\end{enumerate}
Since diagonal $W^\top \Sigma W$ forms a Lebesgue measure-zero subset of $\R^{D \times b}$ for $b \ge 2$, almost every full-column-rank non-orthogonal generator induces a strictly positive population distortion gap.
\end{theorem}

\begin{proposition}[Quantitative and exponential separation witnesses]
\label{prop:distortion_witnesses}
\leavevmode
\begin{enumerate}
  \item \textbf{(Isotropic $b$-D cube with well-conditioned $W$):} Let $Z \sim \mathrm{Unif}([-2, 2]^b)$ ($b \ge 2$) and let $W$ be block-diagonal with $\lfloor b/2 \rfloor$ blocks $W_0 = \begin{psmallmatrix} 1 & 1/2 \\ 0 & 1 \end{psmallmatrix}$ (plus a $1 \times 1$ unit block if $b$ is odd), so $\kappa(W) < 2$.
  Then the optimal affine sign head suffers a non-vanishing per-coordinate penalty:
  \begin{equation}
    \inf_{P,\, a_{\mathrm{s}}} \E\|Z - W \signpm(P Z + a_{\mathrm{s}})\|_2^2
    \;-\;
    \E\min_{q \in \{\pm 1\}^b} \|Z - W q\|_2^2
    \;\ge\; \frac{\lfloor b/2 \rfloor}{8000}.
  \end{equation}
  \item \textbf{(Exponential 1D threshold gap):} For $Z \sim \mathrm{Unif}[-1, 1]$ quantized to $b$ bits, any $b$-bit affine sign head partitions $[-1, 1]$ into at most $b + 1$ intervals, incurring optimal distortion $D_{\mathrm{aff}}^\star = \frac{1}{3(b+1)^2}$ even with an arbitrary deterministic decoder.
  In contrast, dyadic hypercube synthesis $w_j = 2^{-j}$ with exact nearest-codeword assignment achieves $D_{\mathrm{NN}}^\star = \frac{1}{3 \cdot 4^b}$, yielding an exponential separation ratio $D_{\mathrm{aff}}^\star / D_{\mathrm{NN}}^\star = 4^b / (b+1)^2$.
\end{enumerate}
\end{proposition}

\section{Experiments}
\label{sec:experiments}

We evaluate Non-Orthogonal Binary Hypercube Quantization on CIFAR-10~\citep{krizhevsky2009cifar} under strictly matched bitrates, backbones, training losses, and leakage-free data splits.
Our experiments focus on two core questions aligned with \S\ref{sec:method}--\ref{sec:theory}:
(i) at exact $b = 20$ bits/token ($2^{20}$ implicit states), does our method outperform implicit quantizers (LFQ, \citealp{yu2024magvit2}; BSQ, \citealp{zhao2025bsq}; FSQ, \citealp{mentzer2024fsq}) and explicit multi-codebooks (PQ, \citealp{jegou2011pq}; RVQ, \citealp{zeghidour2022soundstream,lee2022rqvae}) across reconstruction, semantic representation, continuous-subspace Flow generation, and purely discrete autoregressive (AR) modeling (\S\ref{sec:exp_main})?
and (ii) what is the actual end-to-end wall-clock training overhead and GPU Ising solver speed--accuracy Pareto frontier (\S\ref{sec:exp_efficiency})?

\subsection{Experimental Setup and Evaluation Protocol}
\label{sec:exp_setup}

\paragraph{Dataset, splits, and shared backbone.}
All experiments use native $32 \times 32$ CIFAR-10~\citep{krizhevsky2009cifar} with a fixed, leakage-free split (\mname{split\_seed=42}: $45{,}000$ train / $5{,}000$ validation / $10{,}000$ official test); multi-seed runs (\mname{seed=42..45}) vary only model initialization, mini-batch shuffling, augmentation, and solver randomness while keeping the data split fixed.
All Stage-1 tokenizers share an identical \mname{ResNetAttn} encoder--decoder (\mname{base\_ch=64}, $1.53\text{M}$ encoder / $1.19\text{M}$ decoder parameters) downsampling $32\times 32 \to 8\times 8$ ($M = 64$ tokens/image) at exact nominal bitrate $b = 20$ bits/token ($2^{20} = 1{,}048{,}576$ states), trained for $150$ epochs with identical composite losses ($\ell_1$, MSE, VGG16 LPIPS perceptual~\citep{zhang2018lpips}, SN-PatchGAN~\citep{miyato2018sn} with DiffAugment~\citep{zhao2020diffaugment} and Lazy R1~\citep{karras2020stylegan2}, plus frozen DINOv2-ViT-S/14~\citep{oquab2024dinov2} semantic alignment $\mathrm{VF}@z_q$~\citep{yao2025vavae} at weight $0.25$) and ModelEMA ($0.999$).
We evaluate two primary Hypercube variants: compact square \mname{zq20} ($D = b = 20$, $1.60\text{ KiB}$ codebook, zero linear nullspace) and overparameterized \mname{zq64} ($D = 64, b = 20$, $5.12\text{ KiB}$ codebook), with default $\kappa_{\max} = 8$, $m = 2$, and \mname{BlockExactGEMM} ($N_{\mathrm{rst}}=4, n_{\mathrm{sw}}=3, b_{\max}=10$).

\paragraph{Downstream generative priors and strict discrete deployment.}
Every Stage-1 metric and downstream code export follows the deterministic deployment path $x \mapsto f_\theta(x) \mapsto \mathcal{Q}_W(Z) W^\top \mapsto g_\phi(C)$ with zero ADMM state.
We assess downstream generative suitability under \emph{both} continuous and purely discrete paradigms:
(1) \emph{Stage-2 DiT-Flow}: a shared 12-layer DiT-S~\citep{peebles2023dit} ($32.5\text{M}$ parameters, QK-Norm~\citep{henry2020qknorm}, Rectified Flow~\citep{liu2023rectified} in the lossless whitened Rank-$b$ codebook subspace, limited-interval CFG $[0.10, 0.85]$~\citep{kynkaanniemi2024interval}) trained for $300$ epochs; all reported generation scores evaluate \emph{strictly discrete projected samples} (\mname{DiT-proj}) after projecting continuous ODE outputs onto the $2^{20}$ discrete vertices via $\mathcal{Q}_W$;
(2) \emph{Purely Discrete AR Prior}: a parameter- and vocabulary-matched grouped causal Transformer ($5{,}299{,}712$ parameters, $2 \times 10\text{-bit}$ groups, exact vocabulary $V = 1{,}024$ per group, sequence length $128$, including balanced $(8,8,4,4)\times 2$ grouping for FSQ) reporting exact discrete test negative log-likelihood (bits/img).
Native $32\times 32$ rFID32 / gFID32~\citep{heusel2017fid} and gIS~\citep{salimans2016is} are computed with antialiased Inception-v3 resizing ($10{,}000$ test reconstructions; $5{,}000$ generated images vs.\ $10{,}000$ test images, plus $50{,}000$ training images \mname{tr50k} for community comparison), complemented by VGG-16 k-NN Precision/Recall ($k=3$, \citealp{kynkaanniemi2019pr}), linear/conv probing on quantized latents (Lin~$z_q$, Conv~$z_q$), retrieval mAP@50, and $15\%$ latent-noise bit-flip robustness (Flip15\%).

\subsection{Main 20-Bit Benchmark: Reconstruction, Representation, Flow, and Discrete AR}
\label{sec:exp_main}

Table~\ref{tab:cifar10_main} presents our primary multi-seed benchmark across implicit 20-bit quantizers alongside controlled single-seed comparisons against explicit multi-codebooks (\mname{PQ}, \mname{RVQ}) and alternative FSQ levels.

\begin{table}[t]
\centering
\caption{\textbf{Core 20-bit CIFAR-10 benchmark ($8\times 8$ latent grid, $2^{20}$ states, fixed \mname{split\_seed=42}).} Top: 4-seed mean$\pm$std (seeds 42--45) for all implicit quantizers, reporting both 4-seed gFID32 and strict identical-recipe 3-seed gFID32 (seeds 43--45, 300-ep DiT-S without mask fine-tuning), plus matched-parameter ($5.30\text{M}$, $V=1024$) purely discrete AR Test NLL (seed 42). Bottom: 20-bit explicit multi-codebook and alternative FSQ baselines (seed 42, same 300-ep DiT-S recipe). All generation scores use strict discrete projection (\mname{DiT-proj}) at CFG $=2.0$.}
\label{tab:cifar10_main}
\vspace{0.3em}
\scriptsize
\setlength{\tabcolsep}{1.5pt}
\begin{tabular}{@{}lccccccccc@{}}
\toprule
\textbf{Model} & \textbf{CB} & \textbf{PSNR$\uparrow$} & \textbf{rFID32$\downarrow$} & \textbf{Lin $z_q$$\uparrow$} & \textbf{Conv $z_q$$\uparrow$} & \textbf{mAP@50$\uparrow$} & \textbf{gFID32 (4s/3s)$\downarrow$} & \textbf{gIS$\uparrow$} & \textbf{AR NLL$\downarrow$} \\
\midrule
\multicolumn{10}{@{}l}{\textit{Implicit 20-bit quantizers (4-seed mean $\pm$ std; AR NLL on seed 42, $2\times 1024$ vocab)}} \\
\textbf{HC (\mname{zq20})} & \textbf{1.6\,KB} & $27.37{\pm}0.01$ & $\mathbf{9.61{\pm}0.11}$ & $52.8{\pm}0.9$ & $70.4{\pm}0.8$ & $\mathbf{43.7{\pm}0.2}$ & $\mathbf{17.93{\pm}0.37}/\mathbf{18.03{\pm}0.39}$ & $\mathbf{7.60{\pm}0.08}$ & $969.64$ \\
\textbf{HC (\mname{zq64})} & \textbf{5.1\,KB} & $27.02{\pm}0.06$ & $9.99{\pm}0.22$ & $\mathbf{54.4{\pm}0.6}$ & $\mathbf{70.5{\pm}1.2}$ & $\mathbf{43.7{\pm}0.2}$ & $18.58{\pm}0.72/18.91{\pm}0.33$ & $7.56{\pm}0.03$ & $\mathbf{963.38}$ \\
LFQ ($D\!=\!20$) & 0\,B & $27.10{\pm}0.16$ & $10.81{\pm}0.27$ & $47.1{\pm}0.9$ & $65.5{\pm}0.8$ & $40.2{\pm}0.6$ & $19.09{\pm}0.38/19.23{\pm}0.31$ & $7.55{\pm}0.06$ & $985.25$ \\
BSQ ($D\!=\!64$) & 5.1\,KB & $25.76{\pm}0.13$ & $11.97{\pm}0.22$ & $46.1{\pm}0.9$ & $64.7{\pm}0.6$ & $40.8{\pm}0.3$ & $19.52{\pm}0.15/19.55{\pm}0.17$ & $7.53{\pm}0.14$ & $1010.38$ \\
FSQ ($8^4 4^4$) & 32\,B & $\mathbf{28.84{\pm}0.02}$ & $11.37{\pm}0.09$ & $35.8{\pm}1.7$ & $60.5{\pm}0.7$ & $41.5{\pm}0.7$ & $20.86{\pm}0.44/20.83{\pm}0.53$ & $7.31{\pm}0.05$ & $1060.31$ \\
\midrule
\multicolumn{10}{@{}l}{\textit{Alternative scalar \& explicit multi-codebook 20-bit baselines (seed 42, matched 300-ep DiT-S)}} \\
FSQ ($4^{10}$) & 40\,B & $27.94$ & $11.15$ & $35.8$ & $64.2$ & $43.1$ & ---/$19.50$ & $7.71$ & --- \\
PQ ($4{\times}5$b) & 16.9\,KB & $26.22$ & $9.71$ & $66.4$ & $72.4$ & $47.4$ & ---/$21.69$ & $7.17$ & --- \\
RVQ ($4{\times}5$b) & 66.0\,KB & $26.10$ & $10.45$ & $65.3$ & $71.9$ & $46.7$ & ---/$24.07$ & $6.86$ & --- \\
PQ ($2{\times}10$b) & 532.5\,KB & $26.29$ & $\mathbf{9.19}$ & $71.1$ & $75.5$ & $48.9$ & ---/$25.50$ & $6.83$ & --- \\
RVQ ($2{\times}10$b) & 1,057\,KB & $26.28$ & $9.43$ & $\mathbf{71.6}$ & $\mathbf{76.3}$ & $\mathbf{50.3}$ & ---/$25.26$ & $6.74$ & --- \\
\bottomrule
\end{tabular}
\end{table}

\begin{figure}[t!]
\centering
\begin{minipage}{0.86\linewidth}
\centering
\newcommand{\clsbox}[1]{\makebox[0.09467\linewidth][c]{\scriptsize\textsf{#1}}}
\newcommand{\clsgap}{\hspace{0.00592\linewidth}}
\noindent\clsbox{airplane}\clsgap\clsbox{auto}\clsgap\clsbox{bird}\clsgap\clsbox{cat}\clsgap\clsbox{deer}\clsgap\clsbox{dog}\clsgap\clsbox{frog}\clsgap\clsbox{horse}\clsgap\clsbox{ship}\clsgap\clsbox{truck}\\[1.5pt]
\includegraphics[width=\linewidth]{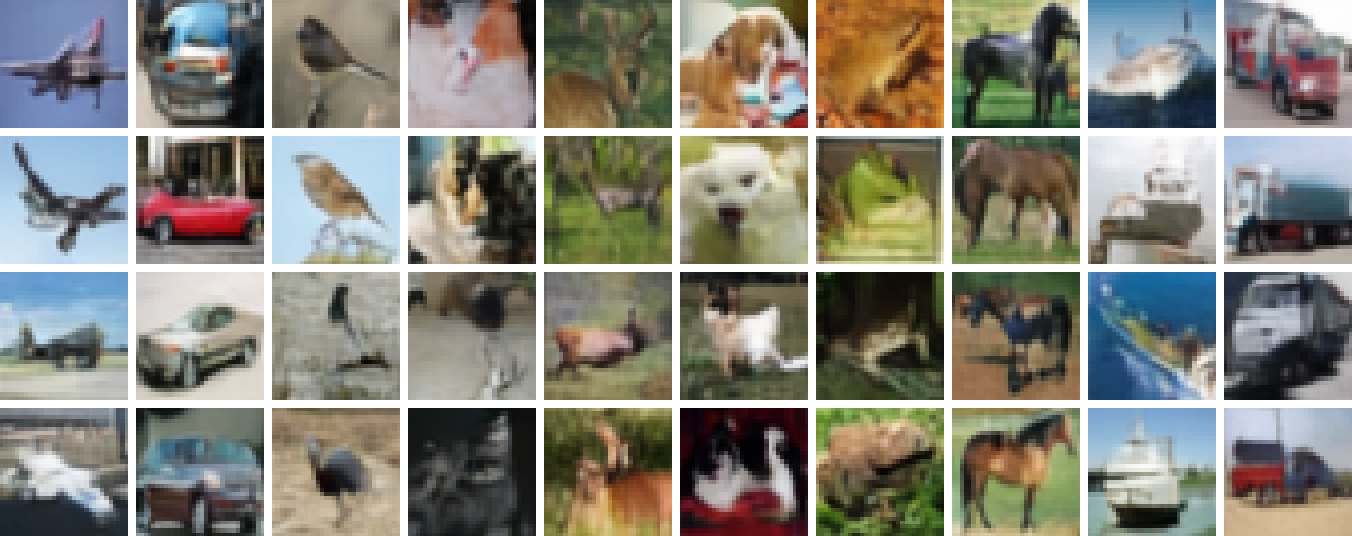}\\[2.5pt]
{\scriptsize (a) \textbf{Hypercube (\mname{zq20})}: $D=20$, $1.6\text{ KB}$ codebook, native $32^2$ gFID32 $= 17.64$ (\mname{tr50k} $= 15.76$), $\Delta_{\mathrm{proj}} = +0.01$.}\\[5.5pt]
\noindent\clsbox{airplane}\clsgap\clsbox{auto}\clsgap\clsbox{bird}\clsgap\clsbox{cat}\clsgap\clsbox{deer}\clsgap\clsbox{dog}\clsgap\clsbox{frog}\clsgap\clsbox{horse}\clsgap\clsbox{ship}\clsgap\clsbox{truck}\\[1.5pt]
\includegraphics[width=\linewidth]{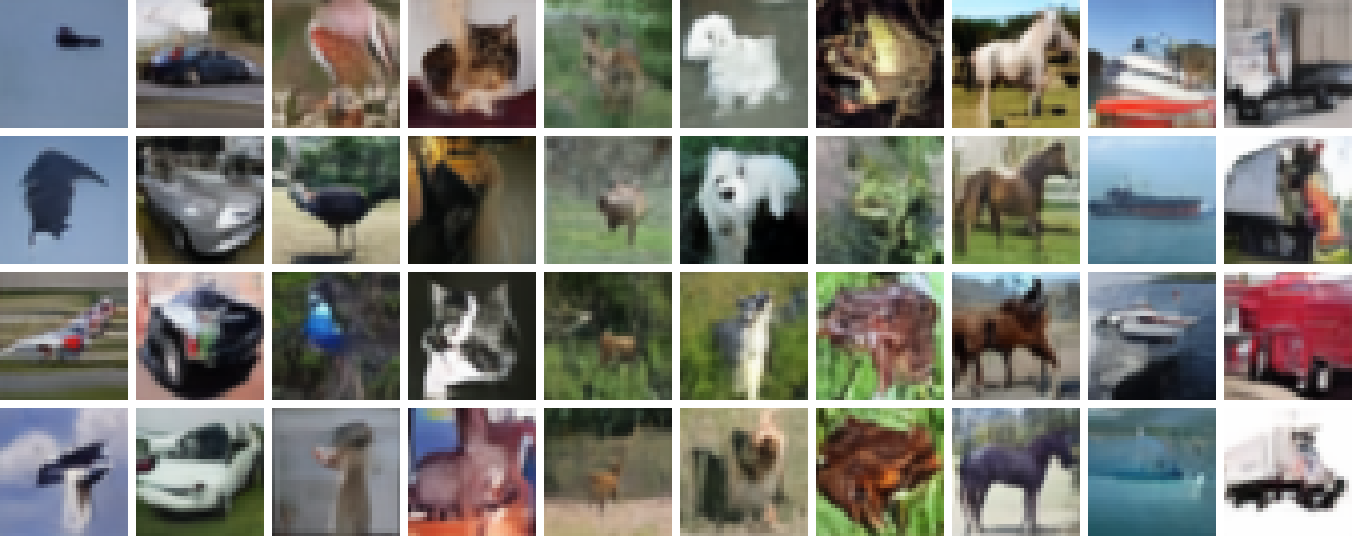}\\[2.5pt]
{\scriptsize (b) \textbf{Hypercube (\mname{zq64})}: $D=64$, $5.1\text{ KB}$ codebook, native $32^2$ gFID32 $= 17.57$ (\mname{tr50k} $= 15.63$), $\Delta_{\mathrm{proj}} = +0.01$.}
\end{minipage}
\vspace{-0.2em}
\caption{\textbf{Uncurated class-conditional CIFAR-10 generations ($32 \times 32$, $b=20$ bits/token, CFG $= 2.0$, seed 42).} Every sample is strictly discrete (\mname{DiT-proj}): Stage-2 DiT-Flow outputs are projected onto the $2^{20}$ binary hypercube vertices via \mname{BlockExactGEMM} and decoded through the frozen Stage-1 decoder. Columns correspond to all 10 CIFAR-10 classes (4 uncurated samples per class).}
\label{fig:cifar10_qualitative}
\end{figure}

\paragraph{Key findings from Table~\ref{tab:cifar10_main}.}
\begin{enumerate}
  \item \textbf{Consistent multi-seed dominance over implicit quantizers.}
  Across all four seeds, compact square \mname{zq20} (only $1.6\text{ KB}$ of codebook parameters) achieves the best reconstruction rFID32 ($9.61 \pm 0.11$) and strict-discrete generation gFID32 ($17.93 \pm 0.37$; strict 3-seed $18.03 \pm 0.39$), outperforming every implicit baseline on $4/4$ seeds with paired gaps $\Delta\mathrm{gFID32} = -1.16 \pm 0.43$ vs.\ LFQ ($-1.20 \pm 0.52$ on strict 3-seed), $-1.59 \pm 0.47$ vs.\ BSQ, and $-2.93 \pm 0.35$ vs.\ FSQ, while reducing rFID32 by $-1.20$ to $-2.36$ and raising Lin~$z_q$ by $+5.7$ to $+17.0\text{ pp}$.
  On seed~42, \mname{zq64} / \mname{zq20} reach gFID32 (\mname{tr50k}) of $\mathbf{15.63}$ / $\mathbf{15.76}$ (vs.\ LFQ $16.76$, BSQ $17.44$, FSQ $19.00$), higher k-NN Recall ($0.495\text{--}0.498$ vs.\ $0.466\text{--}0.483$), negligible continuous-to-discrete projection loss ($\Delta_{\mathrm{proj}} \le 0.01$), and near-zero noise bit-flip rate (Flip15\% $= 0.00\%\text{--}0.02\%$ vs.\ FSQ $6.11\%$).
  Figure~\ref{fig:cifar10_qualitative} showcases uncurated class-conditional strict-discrete (\mname{DiT-proj}) generations across all ten CIFAR-10 classes for both \mname{zq20} and \mname{zq64}, exhibiting sharp object silhouettes, diverse poses, and clean textures free of checkerboard artifacts.
  \item \textbf{Superior discrete predictability under purely discrete AR modeling.}
  Under the strictly matched $5.30\text{M}$-parameter grouped AR prior, \mname{zq64} ($963.38\text{ bits/img}$) and \mname{zq20} ($969.64\text{ bits/img}$) save $21.9 / 15.6\text{ bits/img}$ over LFQ, $47.0 / 40.7\text{ bits/img}$ over BSQ, and $96.9 / 90.7\text{ bits/img}$ over FSQ, confirming that non-orthogonal hypercube codes are substantially more structured for both continuous Flow and discrete sequence priors.
  \item \textbf{Generation--representation tradeoff vs.\ explicit multi-codebooks.}
  Explicit multi-codebooks (\mname{PQ}/\mname{RVQ}) expand lookup capacity by $104\times\text{--}660\times$ ($532\text{--}1{,}057\text{ KB}$) and excel at linear probing, yet suffer severe Stage-2 degradation (gFID32 $21.69\text{--}25.50$, trailing \mname{zq20} by $+3.7$ to $+7.5$ points even after automatic dead-axis truncation yields $\Delta_{\mathrm{proj}} \approx 0$), because unstructured lookup tables disperse discrete vertices across $56\text{--}64$ ambient dimensions.
  (Bitrate scaling across $b \in \{8, 12, 16, 20\}$ exhibits smooth monotonic gains for Hypercube: rFID32 $17.05 \to 14.29 \to 11.41 \to 9.61$ and gFID32 $23.04 \to 21.02 \to 19.25 \to 17.57$.)
\end{enumerate}

\subsection{System Efficiency and GPU Ising Solver Pareto}
\label{sec:exp_efficiency}

Table~\ref{tab:cifar10_system} reports real end-to-end 150-epoch training cost on a single RTX~4090 alongside the batched GPU Ising solver Pareto benchmark ($b = 12$ against exact enumeration oracle; $b = 20$ against \mname{BlockExactGEMM} $16\times 6$).

\begin{table}[t!]
\centering
\caption{\textbf{End-to-end system efficiency (single RTX 4090, full 150-epoch Stage-1 training) and GPU Ising solver speed--accuracy Pareto.} Left: wall-clock training time, peak VRAM, and codebook storage. Right: batched QUBO solver latency and relative energy gap (\mname{rel\_gap} $\downarrow$) at $b=12$ (vs.\ exact enumeration) and $b=20$ (vs.\ \mname{GEMM 16x6}).}
\label{tab:cifar10_system}
\vspace{0.3em}
\scriptsize
\setlength{\tabcolsep}{4pt}
\begin{tabular}{@{}lccc@{\hspace{12pt}}lcccc@{}}
\toprule
\multicolumn{4}{@{}l}{\textbf{(a) Full 150-Epoch Training Cost (RTX 4090)}} & \multicolumn{5}{@{}l}{\textbf{(b) Batched GPU Ising Solver Pareto}} \\
\cmidrule(r{10pt}){1-4} \cmidrule{5-9}
\textbf{Model} & \textbf{Codebook} & \textbf{Time (h)} & \textbf{VRAM} & \textbf{Solver} & \textbf{$b\!=\!12$ ms} & \textbf{Gap} & \textbf{$b\!=\!20$ ms} & \textbf{Gap} \\
\midrule
\textbf{HC (\mname{zq64})} & \textbf{5.1\,KB} & $1.72$ ($+15\%$) & 3,466\,MB & \mname{linear\_round} ($J\!=\!0$) & $1.79$ & $78.1\%$ & $2.36$ & $123.4\%$ \\
BSQ ($D\!=\!64$) & 5.1\,KB & $1.49$ ($1.00\times$) & 3,456\,MB & \mname{CD} ($r\!=\!8, p\!=\!5$) & $6.37$ & $5.41\%$ & $10.30$ & $22.22\%$ \\
FSQ ($8^4 4^4$) & 32\,B & $1.27$ ($0.85\times$) & 3,437\,MB & \mname{CD} ($r\!=\!16, p\!=\!20$) & $9.04$ & $1.96\%$ & $17.90$ & $12.85\%$ \\
PQ ($2\!\times\!10$b) & 532.5\,KB & $1.30$ ($0.87\times$) & 3,453\,MB & \textbf{\mname{GEMM} ($4,3$, default)} & $2.22$ & $5.05\%$ & $\mathbf{2.39}$ & $\mathbf{10.50\%}$ \\
RVQ ($2\!\times\!10$b) & 1,056.8\,KB & $1.29$ ($0.87\times$) & 3,460\,MB & \mname{GEMM} ($8,4$, eval) & $2.76$ & $2.07\%$ & $3.28$ & $3.94\%$ \\
& & & & \mname{ExactEnum} ($b\!\le\!12$) & $\mathbf{0.16}$ & $\mathbf{0.00\%}$ & --- & --- \\
\bottomrule
\end{tabular}
\end{table}

\paragraph{Low overhead and strict Pareto dominance of \mname{BlockExactGEMM}.}
In full Stage-1 training (including LPIPS, SN-PatchGAN, and DINOv2 VF losses), \mname{HC (zq64)} adds only $+15\%$ wall-clock time over BSQ ($1.72\text{h}$ vs.\ $1.49\text{h}$) and $+10\text{ MB}$ peak VRAM ($3{,}466$ vs.\ $3{,}456\text{ MB}$), while requiring $104\times\text{--}206\times$ less codebook storage than $2\times 10$-bit PQ/RVQ.
On the solver side, ignoring off-diagonal coupling via \mname{linear\_round} incurs massive energy gaps of $78.1\%$ ($b=12$) and $123.4\%$ ($b=20$), empirically reinforcing Theorem~\ref{thm:affine_sign_iff}.
At $b = 20$, our default GPU \mname{BlockExactGEMM} ($N_{\mathrm{rst}}=4, n_{\mathrm{sw}}=3$) runs in $2.39\text{ ms}$---$7.5\times$ faster than strong coordinate descent \mname{CD} ($16, 20$; $17.90\text{ ms}$) while achieving a strictly lower energy gap ($10.50\%$ vs.\ $12.85\%$); doubling to $(8, 4)$ reaches $3.94\%$ gap in $3.28\text{ ms}$ ($5.5\times$ faster than \mname{CD}).

\section{Conclusion}
\label{sec:conclusion}

We introduced \emph{Non-Orthogonal Binary Hypercube Quantization}, a compact implicit discrete representation framework that retains the $O(Db)$ parameter efficiency of binary lookup-free tokenizers while lifting both spherical encoder normalization and codebook orthogonality restrictions.
By coupling transient mini-batch finite-step Split-ADMM (with zero persistent dataset state and stateless single-pass deployment), a shared-coupling GPU \mname{BlockExactGEMM} Ising solver, exact Frobenius spectral-cone \mname{Projected-EMA}, and $O(M^2 b)$ differentiable mean-field R\'enyi-2 entropy regularization, our method makes coupled non-orthogonal discrete training both stable and practical.
Theoretically, we proved a matched-objective global primal infimum hierarchy $\infours \le \infnorm \le \infbsq$ across equal- and high-dimensional architectures, quantified the radial alignment penalty of unit-norm bottlenecks, and established an exact diagonal-Gram characterization proving that affine sign quantizers are strictly suboptimal in population distortion for almost every non-orthogonal generator.
Empirically, under strictly controlled 20-bit ($2^{20}$ states) CIFAR-10 benchmarks, our $1.6\text{ KB}$ \mname{zq20} and $5.1\text{ KB}$ \mname{zq64} tokenizers consistently outperform LFQ, BSQ, FSQ, PQ, and RVQ on strict-discrete DiT-Flow generation and matched purely discrete AR likelihood at only $+15\%$ wall-clock training overhead over BSQ.


\clearpage
\appendix
\setcounter{section}{0}
\renewcommand{\thesection}{\Alph{section}}

\section{Complete Formal Proofs}
\label{app:proofs}

\subsection{Proofs for Section~\ref{sec:theory_hierarchy} (Global Primal Infimum Hierarchy)}

\begin{proof}[Proof of Lemma~\ref{lem:nn_binding}]
Since $U^\top U = I_b$ and $S \in \{-1, +1\}^{M \times b}$, we have
\begin{equation*}
  \|S W_B(U)^\top\|_F^2 = \frac{1}{b}\tr(S U^\top U S^\top) = \frac{1}{b}\|S\|_F^2 = \frac{M b}{b} = M.
\end{equation*}
Expanding the squared Frobenius norm yields
\begin{equation*}
  \|Z - S W_B(U)^\top\|_F^2
  = \|Z\|_F^2 + M - \frac{2}{\sqrt{b}}\tr(U^\top Z^\top S)
  = \|Z\|_F^2 + M - \frac{2}{\sqrt{b}}\sum_{i=1}^{M}\sum_{j=1}^{b} (Z U)_{ij} S_{ij}.
\end{equation*}
The first two terms are independent of $S$, so minimizing the norm is equivalent to maximizing each summand $(Z U)_{ij} S_{ij}$ independently.
When $(Z U)_{ij} \neq 0$, the unique maximizer is $S_{ij} = \operatorname{sign}((Z U)_{ij})$; when $(Z U)_{ij} = 0$, both $\pm 1$ are optimal.
Hence $q_B(Z U)$ always belongs to the global minimizer set and is unique if $Z U$ has no zero entries.
\end{proof}

\begin{proof}[Proof of Lemma~\ref{lem:epigraph_transfer}]
Define the epigraph-lifted feasible sets:
\begin{align*}
  \mathcal{K}_{\mathrm{bsq}} &:= \{(Z, s, \phi, W, Q) : (Z, s) \in \Gamma_{\mathrm{bsq}},\; \phi \in \Phi,\; W = W_B,\; Q = q_B(Z)\}, \\
  \mathcal{K}_{\mathrm{norm}} &:= \{(Z, s, \phi, W, Q) : (Z, s) \in \Gamma_{\mathrm{norm}},\; \phi \in \Phi,\; W \in \Wset,\; Q \in \Qset\}, \\
  \mathcal{K}_{\mathrm{ours}} &:= \{(Z, s, \phi, W, Q) : (Z, s) \in \Gamma_{\mathrm{ours}},\; \phi \in \Phi,\; W \in \Wset,\; Q \in \Qset\}.
\end{align*}
First, $\inf_{\xi \in \mathcal{K}_j} \mathcal{J}(\xi) = \inf_j$ for each $j$: any parameterized feasible point yields $(T_j(\theta), \omega_j(\theta)) \in \Gamma_j$ with identical objective, so $\inf_{\mathcal{K}_j} \mathcal{J} \le \inf_j$; conversely, any $(Z, s) \in \Gamma_j$ has a realizing $\theta \in \Theta_j$ with $T_j(\theta) = Z$ and $\omega_j(\theta) \le s$, and monotonicity of $\mathcal{J}$ in $s$ gives $\inf_j \le \inf_{\mathcal{K}_j} \mathcal{J}$.
Second, $\Gamma_{\mathrm{bsq}} \subseteq \Gamma_{\mathrm{norm}} \subseteq \Gamma_{\mathrm{ours}}$ together with $W_B \in \Wset$ and $q_B(Z) \in \Qset$ implies $\mathcal{K}_{\mathrm{bsq}} \subseteq \mathcal{K}_{\mathrm{norm}} \subseteq \mathcal{K}_{\mathrm{ours}}$.
Taking the infimum of the same scalar functional $\mathcal{J}$ over nested nonempty sets yields $\infours \le \infnorm \le \infbsq$.
\end{proof}

\begin{proof}[Proof of Theorem~\ref{thm:right_equal_dim}]
Fix any admissible BSQ parameters $(\theta, \phi) \in \Theta_{\mathrm{bsq}} \times \Phi$ and set $Z_\theta := N(\widetilde{f}_\theta(X))$.
In the normalized free-code problem, retain $(\theta, \phi)$ identically and pick $W := W_B = I_b/\sqrt{b} \in \Wset$ and $Q := q_B(Z_\theta) \in \Qset$.
Every term in~\eqref{eq:common_objective} is identical at this feasible tuple, so
\begin{equation*}
  \infnorm \;\le\; \inf_{W \in \Wset,\, Q \in \Qset} \mathcal{J}(Z_\theta, \omega(\theta), \phi, W, Q)
  \;\le\; \mathcal{J}(Z_\theta, \omega(\theta), \phi, W_B, q_B(Z_\theta)).
\end{equation*}
Taking the infimum over $(\theta, \phi) \in \Theta_{\mathrm{bsq}} \times \Phi$ yields $\infnorm \le \infbsq$.
\end{proof}

\begin{proof}[Proof of Theorem~\ref{thm:right_high_dim}]
Take any admissible BSQ configuration $(\theta, U, \phi)$ where $\theta = (\xi, L, a_{\mathrm{enc}})$, $U \in \St(b, D)$, $V = H_\xi L + \mathbf{1}_M a_{\mathrm{enc}}^\top$, and $V U$ has no zero rows.
Let $P_U := U U^\top \in \R^{D \times D}$ (note $P_U^\top = P_U = P_U^2$ and $P_U (I_D - P_U) = 0$).
Construct the \texttt{norm} tuple
\begin{equation*}
  \theta' := (\xi,\, L P_U,\, P_U a_{\mathrm{enc}}), \qquad
  \phi' := \phi, \qquad
  W := W_B(U) = \frac{1}{\sqrt{b}} U, \qquad
  Q := q_B(V U).
\end{equation*}
We verify all five terms of~\eqref{eq:common_objective}:
\begin{enumerate}
  \item \emph{Exact feature equality and domain admissibility:} Since $(P_U a_{\mathrm{enc}})^\top = a_{\mathrm{enc}}^\top P_U^\top = a_{\mathrm{enc}}^\top P_U$, the new pre-normalization output is $V' = H_\xi (L P_U) + \mathbf{1}_M (a_{\mathrm{enc}}^\top P_U) = V P_U = (V U) U^\top$.
  For each row $v_i'^\top = (v_i^\top U) U^\top$, using $U^\top U = I_b$:
  \begin{equation*}
    \|v_i'\|_2^2 = (v_i^\top U) U^\top U (v_i^\top U)^\top = \|v_i^\top U\|_2^2 > 0.
  \end{equation*}
  Thus $V'$ has no zero rows ($\theta' \in \Theta_{\mathrm{norm}}$), and direct $D$-dimensional normalization satisfies
  \begin{equation*}
    N(v_i'^\top) = \frac{(v_i^\top U) U^\top}{\|v_i^\top U\|_2} = N(v_i^\top U) U^\top = z_{B, i}^\top \implies N(V') = Z_B(\theta, U).
  \end{equation*}
  (Notice that equality of row norms $\|v_i'\|_2 = \|v_i^\top U\|_2$ preserves $N_\varepsilon(V') = N_\varepsilon(VU) U^\top$ even under $\varepsilon$-stabilized normalization.)
  \item \emph{Codebook admissibility and penalty:} $W^\top W = \frac{1}{b} U^\top U = \frac{1}{b} I_b$, so all $b$ singular values equal $1/\sqrt{b}$, giving $\kappa(W) = 1 \le \kappa_{\max}$, $W \in \Wset$, and $\|W\|_F^2 = \tr(W^\top W) = 1 = \|W_B(U)\|_F^2$.
  \item \emph{Task and alignment losses:} $Q W^\top = \frac{1}{\sqrt{b}} Q U^\top = Q W_B(U)^\top$ and $\phi' = \phi$, so $\Ltask$ and $\nu$ are unchanged.
  By right-isometry $\|A U^\top\|_F^2 = \tr(A U^\top U A^\top) = \|A\|_F^2$,
  \begin{equation*}
    \|N(V') - Q W^\top\|_F^2 = \|Z_B - Q W_B(U)^\top\|_F^2 = \bigl\|N(VU) - Q/\sqrt{b}\bigr\|_F^2.
  \end{equation*}
  \item \emph{Feature entropy:} Since $N(V') = Z_B$ and $W = W_B(U)$, any identically defined $\mathcal{H}(Z, W)$ coincides.
  In particular, for $\Hmf$ in~\eqref{eq:mf_renyi2}, $G = W^\top W = \frac{1}{b}I_b \Rightarrow J = 0$ and the local fields satisfy $N(V') W = N(VU) U^\top U / \sqrt{b} = N(VU)/\sqrt{b} = Z_B W_B(U)$, collapsing~\eqref{eq:mf_update} identically to BSQ's factorized posteriors.
  \item \emph{Encoder regularization:} By~\eqref{eq:proj_nonexpansive}, $\omega(\theta') = \omega_{\mathrm{bb}}(\xi) + \omega_{\mathrm{head}}(L P_U, P_U a_{\mathrm{enc}}) \le \omega(\theta)$.
  Specifically, for $\ell_2$ weight decay, the orthogonal decompositions $L = L P_U + L(I_D - P_U)$ and $a_{\mathrm{enc}} = P_U a_{\mathrm{enc}} + (I_D - P_U) a_{\mathrm{enc}}$ satisfy
  \begin{equation*}
    \langle L P_U,\, L(I_D - P_U) \rangle_F
    = \tr\bigl(P_U^\top L^\top L (I_D - P_U)\bigr)
    = \tr\bigl(L^\top L (I_D - P_U) P_U\bigr) = 0,
  \end{equation*}
  whence $\|L P_U\|_F^2 = \|L\|_F^2 - \|L(I_D - P_U)\|_F^2 \le \|L\|_F^2$ and $\|P_U a_{\mathrm{enc}}\|_2^2 = \|a_{\mathrm{enc}}\|_2^2 - \|(I_D - P_U)a_{\mathrm{enc}}\|_2^2 \le \|a_{\mathrm{enc}}\|_2^2$.
\end{enumerate}
Hence $\infnorm \le \mathcal{J}(N(V'), \omega(\theta'), \phi, W_B(U), q_B(VU)) \le \mathcal{J}(Z_B(\theta, U), \omega(\theta), \phi, W_B(U), q_B(VU))$.
Taking the infimum over all admissible BSQ configurations $(\theta, U, \phi)$ proves $\infnorm \le \infbsq$.
\end{proof}

\begin{proof}[Proof of Theorem~\ref{thm:left_rescaling}]
The right inequality $\infnorm \le \infbsq$ holds by Theorem~\ref{thm:right_equal_dim} or~\ref{thm:right_high_dim}.
Fix any admissible \texttt{norm} configuration $(\theta, \phi, W, Q)$ with raw output $V = \widetilde{f}_\theta(X)$, $Z = N(V)$, $C = Q W^\top$, task loss $R := \Ltask(\phi, C)$, and regularizers $\omega := \omega(\theta)$, $\nu := \nu(\phi)$.
For any $t \in (0, 1]$, construct the \texttt{ours} configuration $(\theta_t, \phi_t, W_t, Q)$ by scaling the encoder affine readout by $t$ (giving $V_t = t V$ and $\omega(\theta_t) \le \omega$), setting $W_t := t W \in \Wset$ (giving $C_t = t C$), keeping $Q$ fixed, and replacing the decoder entry matrix $M_{\mathrm{dec}}$ with $M_{\mathrm{dec}}/t$ while keeping $b_{\mathrm{dec}}$ and all downstream layers unchanged ($\nu(\phi_t) \le \nu$).
The decoder entry output is
\begin{equation*}
  C_t (M_{\mathrm{dec}} / t) + \mathbf{1}_M b_{\mathrm{dec}}^\top
  = (t C)(M_{\mathrm{dec}} / t) + \mathbf{1}_M b_{\mathrm{dec}}^\top
  = C M_{\mathrm{dec}} + \mathbf{1}_M b_{\mathrm{dec}}^\top,
\end{equation*}
so $\Ltask(\phi_t, C_t) = R$ identically.
Since $\beta = 0$,
\begin{equation*}
  \infours
  \;\le\; \mathcal{J}(t V, \omega(\theta_t), \phi_t, t W, Q)
  \;\le\; R + \omega + \nu + t^2\!\left(\frac{\lambda}{2M}\|V - C\|_F^2 + \frac{\eta}{2}\|W\|_F^2\right).
\end{equation*}
Letting $t \downarrow 0$ gives $\infours \le R + \omega + \nu \le \mathcal{J}(N(V), \omega, \phi, W, Q)$ by nonnegativity of alignment and codebook penalties.
Taking the infimum over all admissible \texttt{norm} configurations yields $\infours \le \infnorm$.
\end{proof}

\begin{proof}[Proof of Theorem~\ref{thm:left_readout}]
For any admissible \texttt{norm} configuration $(\xi, L, \phi, W, Q)$ (or along a minimizing sequence), put $Z := N(\bar{H}_\xi L)$.
In \texttt{ours}, retain $(\xi, \phi, W, Q)$ and set $L_{\mathrm{ours}} := \bar{H}_\xi^\dagger Z \in \R^{(d_h + 1) \times D}$.
Because $\bar{H}_\xi \bar{H}_\xi^\dagger$ is the orthogonal projector onto $\col(\bar{H}_\xi)$, the hypothesis $\col(Z) \subseteq \col(\bar{H}_\xi)$ gives $\bar{H}_\xi L_{\mathrm{ours}} = \bar{H}_\xi \bar{H}_\xi^\dagger Z = Z$ (for arbitrary $\bar{H}_\xi$, the least-squares residual is $\min_{L'}\|\bar{H}_\xi L' - Z\|_F = \|(I_M - \bar{H}_\xi \bar{H}_\xi^\dagger) Z\|_F$).
Since $\omega_{\mathrm{head}} \equiv 0$, all terms of~\eqref{eq:common_objective} match identically, and taking the infimum (or sequence limit) yields $\infours \le \infnorm$.
\end{proof}

\begin{proof}[Proof of Theorem~\ref{thm:left_relu} and Proposition~\ref{prop:relu_decay_bound}]
We first construct $h_\theta$ interpolating arbitrary targets $z_1, \dots, z_M \in \R^D$ at distinct $x_1, \dots, x_M \in \R^d$.
For $M = 1$, set $B_1 = 0, a_1 = 0, B_2 = 0, a_2 = z_1$.
For $M \ge 2$, the finite union of proper hyperplanes $\bigcup_{i < j} \{u \in \R^d : u^\top (x_i - x_j) = 0\}$ cannot cover $\mathbb{S}^{d-1}$, so there exists $a_{\mathrm{dir}} \in \mathbb{S}^{d-1}$ making $t_i := a_{\mathrm{dir}}^\top x_i$ pairwise distinct.
Relabeling so $t_1 < t_2 < \cdots < t_M$ and defining segment slopes $d_i := (z_{i+1} - z_i) / (t_{i+1} - t_i) \in \R^D$ ($1 \le i \le M-1$), set
\begin{equation}
\label{eq:relu_interp}
  h(x) := z_1 + d_1 \sigma(a_{\mathrm{dir}}^\top x - t_1)
        + \sum_{i=2}^{M-1} (d_i - d_{i-1}) \sigma(a_{\mathrm{dir}}^\top x - t_i),
\end{equation}
which has the two-layer ReLU form with $M - 1$ active hidden neurons (padding extra hidden units with zeros).
At $k = 1$, $\sigma(t_1 - t_i) = 0$ for all $i \ge 1$, giving $h(x_1) = z_1$.
Inductively, on $[t_k, t_{k+1}]$, only neurons $i \le k$ are active, so $h$ has constant slope $d_1 + \sum_{i=2}^k (d_i - d_{i-1}) = d_k$, giving $h(x_{k+1}) = h(x_k) + d_k(t_{k+1} - t_k) = z_{k+1}$.

For Theorem~\ref{thm:left_relu} ($\omega \equiv 0$): given any feasible \texttt{bsq} (resp.\ \texttt{norm}) configuration with row-unit features $Z$, interpolating $Z$ via~\eqref{eq:relu_interp} produces $h(x_i) = z_i = N(h(x_i))$ at zero encoder cost while preserving $(W, Q, \phi)$ and all terms of~\eqref{eq:common_objective}, proving $\infours \le \infnorm \le \infbsq$.

For Proposition~\ref{prop:relu_decay_bound} ($\omega(\theta) = \frac{\gamma_{\mathrm{wd}}}{2}\|\theta\|_2^2$): $\infnorm \le \infbsq$ follows directly from Theorem~\ref{thm:right_high_dim} since $(B_2, a_2)$ is an affine readout with $\ell_2$ penalty.
For $\infours \le \infnorm + \frac{\gamma_{\mathrm{wd}}}{2} C_X$, interpolate the unit-norm rows of $Z$ via~\eqref{eq:relu_interp}.
For $M=1$, $\|\theta\|_2^2 = \|z_1\|_2^2 = 1 = C_X$.
For $M \ge 2$: $\|B_1\|_F^2 = (M-1)\|a_{\mathrm{dir}}\|_2^2 = M-1$; $\|a_1\|_2^2 = \sum_{i=1}^{M-1} t_i^2 \le (M-1)T_X^2$; $\|a_2\|_2^2 = \|z_1\|_2^2 = 1$; and $\|z_i\|_2 = 1$ gives $\|d_i\|_2 \le 2/\delta_X$, hence $\|d_1\|_2 \le 2/\delta_X \le 4/\delta_X$ and $\|d_i - d_{i-1}\|_2 \le 4/\delta_X$, yielding $\|B_2\|_F^2 \le (M-1)\frac{16}{\delta_X^2}$.
Summing the four blocks gives $\|\theta\|_2^2 \le C_X$.
Retaining $(\phi, W, Q)$ leaves all non-encoder terms unchanged, and $\omega(\theta_{\mathrm{norm}}) \ge 0$ implies $\infours \le \mathcal{J}_{\mathrm{norm}} + \frac{\gamma_{\mathrm{wd}}}{2} C_X$; taking the infimum concludes the proof.
\end{proof}

\subsection{Proofs for Section~\ref{sec:theory_boundaries} (Geometry and Strict Separation)}

\begin{proof}[Proof of Proposition~\ref{prop:radial_alignment}]
Choosing $v = c$ achieves $\|v - c\|_2^2 = 0$.
For $\|z\|_2 = 1$, Cauchy--Schwarz gives $z^\top c \le \|c\|_2$, so $\|z - c\|_2^2 = 1 + \|c\|_2^2 - 2 z^\top c \ge (\|c\|_2 - 1)^2$, with equality at $z = c/\|c\|_2$ (or any unit $z$ if $c=0$).
Summing over $i=1,\dots,M$ yields~\eqref{eq:radial_floor}.
The Jacobian of $N$ at $v \neq 0$ is $J_N(v) = \frac{1}{r}(I_D - z z^\top)$, which annihilates $z$; by the chain rule,
\begin{equation*}
  \nabla_v\!\left(\frac{\lambda}{2M}\|N(v) - c\|_2^2\right)
  = \frac{\lambda}{M} J_N(v)^\top (z - c)
  = -\frac{\lambda}{M r}(I_D - z z^\top) c. \qedhere
\end{equation*}
\end{proof}

\begin{proof}[Proof of Proposition~\ref{prop:strict_separation}]
At $M=D=b=1$, $x=2$, identity decoder, $\Ltask(y) = \frac{1}{2}(y - 2)^2$, $\eta = \beta = 0$, zero network regularization:
(i) \texttt{bsq} restricts $z, q, c \in \{-1,+1\}$ with $q=z=c$; picking $c=1$ yields $\infbsq = \frac{1}{2}(1-2)^2 = \frac{1}{2}$.
(ii) \texttt{norm} restricts $z \in \{-1,+1\}$ while $c = w q \in \R$ is free; completing the square gives
\begin{equation*}
  \frac{1}{2}(c - 2)^2 + \frac{\lambda}{2}(c - z)^2
  = \frac{1 + \lambda}{2}\!\left(c - \frac{2 + \lambda z}{1 + \lambda}\right)^2 + \frac{\lambda(2 - z)^2}{2(1 + \lambda)},
\end{equation*}
minimized at $z = 1, c = \frac{2+\lambda}{1+\lambda}$ with value $\infnorm = \frac{\lambda}{2(1+\lambda)} < \frac{1}{2}$.
(iii) \texttt{ours} takes $z = c = 2$ ($w = 2, q = 1$), attaining $\infours = 0$.
\end{proof}

\subsection{Proofs for Section~\ref{sec:theory_distortion} (Non-Orthogonal Distortion Separation)}

\begin{proof}[Proof of Theorem~\ref{thm:affine_sign_iff}]
Dropping terms independent of $q$, minimizing $c(z, q)$ is equivalent to minimizing $E(f, q) := \frac{1}{2} q^\top G_\Sigma q - f^\top q$, where $f := W^\top \Sigma z \in \R^b$.
\emph{Sufficiency:} If $G_\Sigma$ is diagonal, $q_j^2 = 1$ makes the quadratic term constant, so $q^\star(z) = \signpm(W^\top \Sigma z)$ is an exact affine sign head everywhere.
\emph{Necessity:} Suppose $(G_\Sigma)_{ij} \neq 0$ for some $i \neq j$.
Since $W$ has full column rank and $\Sigma \succ 0$, $W^\top \Sigma$ has full row rank $b$, so $z$ can be linearly reparameterized as $(f, \xi)$.
Fix bit $i$ and any pattern $s \in \{-1, +1\}^{b-1}$ for the remaining $b - 1$ bits.
Choose the open region where each $f_k$ ($k \neq i$) has sign $s_k$ and magnitude $|f_k| > \sum_{l \neq k} |(G_\Sigma)_{kl}|$; on this open set, flipping bit $k$ strictly increases $E(f, q)$, forcing $q_k^\star = s_k$ for all $k \neq i$.
Consequently, the unique optimal $i$-th bit on this open set is $q_i^\star = \signpm\bigl(f_i - \sum_{k \neq i} (G_\Sigma)_{ik} s_k\bigr)$ away from the hyperplane $f_i = \sum_{k \neq i} (G_\Sigma)_{ik} s_k$.
Flipping $s_j \mapsto -s_j$ shifts this optimal decision hyperplane strictly in parallel by $2|(G_\Sigma)_{ij}| > 0$.
No single affine hyperplane $\{z : p_i^\top z + a_{\mathrm{s}, i} = 0\}$ can contain two distinct parallel relative open patches; hence every affine sign head disagrees with the unique optimum on a nonempty open subset of $\R^D$.
Under a full-support absolutely continuous law with $\E\|Z\|_2^2 < \infty$, every nonempty open set has positive probability, giving strict suboptimality for each fixed $(P, a_{\mathrm{s}})$.
Normalizing each row $(p_k^\top, a_{\mathrm{s}, k})$ onto $\mathbb{S}^D$ yields a compact parameter space; by absolute continuity, zero hyperplanes have probability zero, so dominated convergence (using $\E\|Z\|_2^2 < \infty$) implies continuity of the expected distortion on the compact set, ensuring the minimum over $(P, a_{\mathrm{s}})$ is attained and therefore strictly exceeds $\E[c(Z, q^\star(Z))]$.
\end{proof}

\begin{proof}[Proof of Proposition~\ref{prop:distortion_witnesses}]
\emph{(1) Isotropic cube:} Consider one 2D block $W_0 = \begin{psmallmatrix} 1 & 1/2 \\ 0 & 1 \end{psmallmatrix}$ on $(s, t) \in [-2, 2]^2$.
The four codewords are $(\frac{3}{2}, 1), (-\frac{1}{2}, 1), (\frac{1}{2}, -1), (-\frac{3}{2}, -1)$ for $(+,+), (-,+), (+,-), (-,-)$.
On the upper strip $s \in [-1, 1], t \in [1, 2]$, the optimal row is top and bit~1 has threshold $\tau(t) = +\frac{1}{2}$; on the lower strip $s \in [-1, 1], t \in [-2, -1]$, the optimal row is bottom and bit~1 has threshold $\tau(t) = -\frac{1}{2}$.
Choosing the wrong row incurs extra vertical squared error at least $4$ while optimal horizontal squared error is at most $1$ (net excess $\ge 3$); choosing the right row with the wrong first bit incurs exact excess $4|s - \tau(t)|$, and since $|s - \tau(t)| \le \frac{3}{2}$, any bit-1 error costs at least $2|s - \tau(t)|$.
If an affine bit-1 classifier is non-increasing in $s$, an entire side of $\tau(t)$ is misclassified for each $t$, contributing integral $\ge 1/4$.
If it is increasing in $s$ with affine threshold $L(t)$ and clipped version $\bar{L}(t) = \clip(L(t), -1, 1)$, integrating $2|s - \tau(t)|$ over the misclassified interval between $\bar{L}(t)$ and $\tau(t)$ yields $(\bar{L}(t) - \tau(t))^2$.
If the sum of $t$-integrals over $[1, 2]$ and $[-2, -1]$ were $< \frac{1}{500}$, then each of the three length-$\frac{1}{5}$ intervals $[1, \frac{6}{5}]$, $[\frac{9}{5}, 2]$, and $[-\frac{6}{5}, -1]$ would contain a point with $|\bar{L}(t) - \tau(t)| < \frac{1}{10}$ (unclipped).
The first two points force the affine slope $|m_L| < \frac{1}{3}$, whereas the first and third force $m_L > \frac{1}{3}$, a contradiction.
Multiplying by the uniform density $\frac{1}{16}$ gives distortion excess $\ge \frac{1}{8000}$ per 2D block.
In $b$ dimensions, conditioning on coordinates outside a given 2D block preserves the uniform law and keeps the bit-1 head 2D-affine, so summing over $\lfloor b/2 \rfloor$ independent blocks gives $\ge \frac{\lfloor b/2 \rfloor}{8000}$.
The eigenvalues of $W_0^\top W_0$ are $\frac{9 \pm \sqrt{17}}{8}$, so $\kappa(W) = \frac{9 + \sqrt{17}}{8} < 2$.

\emph{(2) 1D threshold gap:} Each affine sign bit $\signpm(\alpha_j Z + \delta_j)$ switches sign at most once on $[-1, 1]$, so $b$ bits partition $[-1, 1]$ into at most $k \le b + 1$ intervals of lengths $L_1, \dots, L_k$ ($\sum_r L_r = 2$).
On an interval of length $L$, midpoint reconstruction is optimal with contribution $\frac{1}{2}\int_{-L/2}^{L/2} u^2\,du = \frac{L^3}{24}$.
By Jensen's inequality, $\sum_{r=1}^k \frac{L_r^3}{24} \ge \frac{k}{24}(2/k)^3 = \frac{1}{3 k^2} \ge \frac{1}{3(b+1)^2}$, achieved by $b$ equispaced thresholds.
Conversely, $w^\top q = \sum_{j=1}^b 2^{-j} q_j$ ranges over the exact midpoints of $2^b$ equal intervals of length $2^{1-b}$ covering $[-1, 1]$, achieving $D_{\mathrm{NN}}^\star = \frac{1}{3 \cdot 4^b}$.
\end{proof}

\section{Closed-Form Orthogonal Hypercube Special Case (\texorpdfstring{$W = V S$}{W = V S})}
\label{app:orthogonal_special_case}

For ablation baselines along the geometric hierarchy (e.g., orthogonal unit-length vs.\ orthogonal per-column scaled hypercubes), restricting $W = V S$ with $V \in \St(b, D)$ and $S = \Diag(s_1, \dots, s_b)$, $s_j \ge s_{\min} \ge 0$, makes $G = W^\top W = S^2$ diagonal ($J = 0$).
Every subproblem of the Split-ADMM loop then admits an exact closed form:
\begin{enumerate}
  \item \emph{Exact bit allocation ($O(MbD)$):} $Q^\star = \signpm(T V)$ (preserving prior signs at exact zeros when $s_j = 0$).
  \item \emph{Stiefel direction update (Orthogonal Procrustes):} Using the DDP-synced EMA cross-moment $\bar{A}_n = \gamma_{\mathrm{ema}} \bar{A}_{n-1} + (1 - \gamma_{\mathrm{ema}})\frac{1}{M} T^\top Q$ and thin SVD $\bar{A}_n S = L_{\mathrm{svd}} \Sigma_{\mathrm{svd}} R_{\mathrm{svd}}^\top$, the global Stiefel maximizer of $\tr(V^\top \bar{A}_n S)$ is the polar factor $V^\star = L_{\mathrm{svd}} R_{\mathrm{svd}}^\top$~\citep{schonemann1966procrustes}.
  \item \emph{Strictly convex column-length update:} At $Q^\star = \signpm(T V)$, $q_{ij}^\star (T V)_{ij} = |(T V)_{ij}|$, giving the exact clipped update
  \begin{equation*}
    s_j^\star = \max\!\left\{ s_{\min},\; \frac{\frac{1}{M}\sum_{i=1}^M |(T V)_{ij}|}{1 + \frac{\eta}{\lambda + \rho}} \right\}, \qquad j = 1, \dots, b.
  \end{equation*}
\end{enumerate}
When $s_1 = \cdots = s_b = 1/\sqrt{b}$ is fixed and $N(\cdot)$ is applied to $T V$, this reduces directly to spherical BSQ with Procrustes frame alignment; relaxing $V^\top V = I_b$ to $W \in \Sk$ recovers our full non-orthogonal hypercube model.

\end{document}